\ifdefined\XeTeXversion\else\pdfoutput=1\fi

\documentclass{article}

\usepackage[T1]{fontenc}
\PassOptionsToPackage{table}{xcolor}
\ifdefined\XeTeXversion
  \usepackage{microtype}
\else
  \usepackage[protrusion=true,expansion=false]{microtype}
\fi
\usepackage{graphicx}
\usepackage{subcaption}
\usepackage{booktabs}
\usepackage{multirow}
\usepackage{makecell}
\usepackage{hyperref}

\usepackage[preprint]{icml2027}

\usepackage{amsmath}
\usepackage{amssymb}
\usepackage{mathtools}
\usepackage{amsthm}
\usepackage[capitalize,noabbrev]{cleveref}

\definecolor{tblhead}{HTML}{EAF4F5}
\definecolor{tblband}{HTML}{F7FAFA}
\definecolor{linkteal}{HTML}{14535E}

\hypersetup{
  pdfauthor={Pengbo Wang},
  colorlinks=true,
  linkcolor=linkteal,
  citecolor=linkteal,
  urlcolor=linkteal
}

\theoremstyle{plain}
\newtheorem{theorem}{Theorem}[section]
\newtheorem{proposition}[theorem]{Proposition}

\theoremstyle{definition}

\theoremstyle{remark}
\newtheorem{remark}[theorem]{Remark}

\icmltitlerunning{Orthogonal Preconditioning Axes: Local Adaptivity and Global Conditioning}

\begin{document}

\twocolumn[
  \icmltitle{Orthogonal Preconditioning Axes in Heavy-Tailed Output Spaces:\\Local Adaptivity Meets Global Spectral Conditioning}

  \icmlsetsymbol{equal}{*}

  \begin{icmlauthorlist}
    \icmlauthor{Pengbo Wang}{bupt}
  \end{icmlauthorlist}

  \icmlaffiliation{bupt}{Beijing University of Posts and Telecommunications, Beijing, China}
  \icmlcorrespondingauthor{Pengbo Wang}{1696280515@bupt.edu.cn}
  \icmlkeywords{Optimization Geometry, Muon, Heavy-Tailed Outputs, Fisher-Rao Pullback, Activation Outliers, Quantization}

  \vskip 0.3in
]

\printAffiliationsAndNotice{}

\begin{abstract}
Modern matrix-orthogonalized optimizers accelerate hidden transformer layers, yet leave heavy-tailed vocabulary output matrices on diagonal AdamW. We prove and verify across a $34\mathrm{M}$--$252\mathrm{M}$ Chinchilla ladder that \textbf{local coordinate adaptivity} and \textbf{global spectral conditioning} form orthogonal preconditioning axes addressing distinct pathologies. Under Zipfian skew, negative softmax gradients on unchosen rare tokens share a rank-$1$ mode aligned with the residual mean $\bar{h}$: diagonal AdamW equalizes row scales across frequencies yet projects this drift onto $\mathrm{sign}(\bar{h})$, collapsing embeddings ($\mathrm{SR}=2.9$--$3.7$). Conversely, dropping second moments fails at steep skew: raw Muon bloats head-to-tail row norms ($2.86\times$) and hurts rare tokens, while AF-Muon V2 stays collapsed ($\mathrm{SR}=3.84$) at $9.4\times$ slower embedding steps. Composing both axes via transposed $\mathrm{NS}_5$ over AdamW moments (\textbf{EmbOrth}: \textbf{$8$ lines, $0.0$\,MB extra state, $<0.5\%$ step overhead}) retains Hybrid Muon's compute scaling while flattening Fisher-Rao pullback spectra ($-82.9\%$ at $252\mathrm{M}$), cutting peak activations $51.5\%$--$73.2\%$, and reducing static $\mathrm{W8A8}$ error $2.81$\,pp vs.\ Hybrid Muon ($18.75$\,pp vs.\ AdamW) at minimal perplexity trade-off. Causal switching, untied dissection, and bias falsification isolate this effect to the softmax output head, establishing a \textbf{Bulk-vs.-Crest law}: spectral conditioning acts not as a perplexity trick, but as an independent geometric lever governing residual outliers and low-bit deployability.
\end{abstract}

\section{Introduction}
\label{sec:intro}

\begin{figure*}[t]
  \centering
  \includegraphics[width=\textwidth]{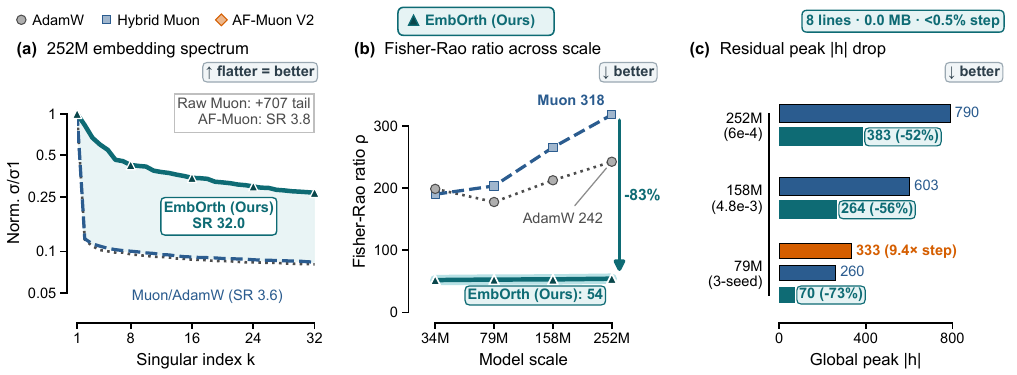}
  \caption{Local-global optimization asymmetry and Adaptive EmbOrth ($8$ lines, $0.0$\,MB extra state, $<0.5\%$ step overhead). \textbf{(a)} Normalized singular spectra at $252\mathrm{M}$ show AdamW and Hybrid Muon collapsing into a low-rank cone, whereas EmbOrth (Ours) preserves a broad spectrum while avoiding Raw Muon's tail crash and AF-Muon V2's collapse. \textbf{(b)} Across $34\mathrm{M}$ to $252\mathrm{M}$ models, the Fisher-Rao pullback ratio climbs under Hybrid Muon and AdamW but stays flat under EmbOrth (Ours). \textbf{(c)} Peak residual activation drops sharply under EmbOrth (Ours) at $252\mathrm{M}$ standard LR, $158\mathrm{M}$ high embedding LR, and $79\mathrm{M}$ three-seed high LR, beating Hybrid Muon and the slower AF-Muon V2.}
  \label{fig:teaser}
\end{figure*}

Why do modern pretraining recipes entrust every hidden projection to matrix-orthogonalized optimizers such as \textbf{Muon} \citep{jordan2024muon,liu2025moonlight}, yet fall back on diagonal AdamW \citep{loshchilov2019adamw} for vocabulary embeddings and tied heads, even when they span half of compact weights (Figure~\ref{fig:teaser})? Beyond any single algorithm, this split asks: \emph{why do heavy-tailed output spaces require both local adaptivity and global spectral conditioning, and how does output geometry shape activations, quantization, and downstream behavior?}

Existing optimizers fail along opposite axes. Under Zipfian skew, diagonal AdamW equalizes head-to-tail gradient scales element-wise yet lacks column coupling: unchosen rare tokens receive negative softmax drift aligned with the batch hidden mean, which coordinate normalization projects onto a shared binary direction, collapsing spectra \citep{gao2019degeneration,ethayarajh2019contextual} and inflating residual outliers \citep{sun2024massive} at high embedding learning rates. Conversely, dropping second moments fails at steep skew: raw Muon over-updates frequent words and hurts tails, while AF-Muon V2 \citep{afmuon2026} stays collapsed at nearly $10\times$ embedding-step cost. \textbf{Local adaptivity and global conditioning thus act orthogonally}: adaptivity balances token scales, while polar preconditioning disperses directional energy.

\begin{figure*}[t]
  \centering
  \includegraphics[width=0.88\textwidth]{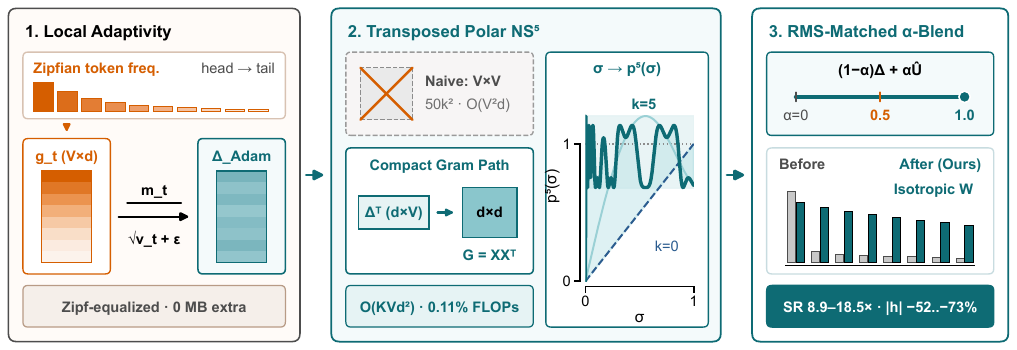}
  \caption{Three-stage EmbOrth update ($8$ lines, $0.0$\,MB extra state, $\approx 0.11\%$ FLOPs). \textbf{(a)} Step~A normalizes Zipf-skewed gradient rows using AdamW moments. \textbf{(b)} Step~B transposes the step to run $\mathrm{NS}_5$ on $d\times d$ Gram matrices. \textbf{(c)} Step~C restores AdamW RMS magnitude, blends via $\alpha$, and applies weight decay.}
  \label{fig:method}
\end{figure*}

To trace the chain from optimizer geometry to activations and tasks, we instantiate \textbf{Adaptive Embedding Orthogonalization (EmbOrth)}, an $8$-line drop-in with zero extra state (Figure~\ref{fig:method}). EmbOrth keeps AdamW normalization upstream, transposes the tall matrix for five Newton-Schulz steps on compact hidden-dimension Gram matrices, and restores update magnitude via RMS-matched blending. Crucially, across a $34\mathrm{M}$--$252\mathrm{M}$ Chinchilla ladder: \textbf{Hybrid Muon drives compute scaling over AdamW, whereas output conditioning acts as an independent geometric lever over activation outliers and 8-bit quantization rather than a perplexity shortcut.}

Controlled theory and interventions yield four findings:
\begin{itemize}
  \item \textbf{Two-axis theory and Zipf boundary (Section~\ref{sec:theory}, Fig.~\ref{fig:tot_causal_phase}a).} We prove how coordinate normalization amplifies a shared rank-$1$ rare-row drift removed cleanly by transposed polar preconditioning; synthetic Zipf sweeps locate raw Muon's skew crossover while EmbOrth stays balanced.
  \item \textbf{Bulk-vs.-Crest law and hysteresis (Sections~\ref{sec:fisher}, \ref{sec:causal_switch}, Fig.~\ref{fig:tot_causal_phase}b--c).} Output Fisher-Rao pullbacks \citep{caycogajic2026msa} explain our $34\mathrm{M}/79\mathrm{M}$ counterexamples: outlier crests track top pullback eigenvalues rather than bulk rank, while mid-training switching proves causation off and hysteresis on.
  \item \textbf{Output-space locality and bias falsification (Section~\ref{sec:universality}, Table~\ref{tab:tot_universality}).} Untied dissection isolates conditioning to softmax heads over input lookups, independent of QK-Norm \citep{dehghani2023vit22b}; explicit output biases absorb unigram priors yet preserve all geometric effects, falsifying pure $1\mathrm{D}$ unigram accounts.
  \item \textbf{Scaling, PTQ, and honest boundaries (Sections~\ref{sec:scaling}--\ref{sec:mechanisms}).} EmbOrth preserves Hybrid Muon's efficiency, halves $252\mathrm{M}$ peaks, trims sinks, cuts $\mathrm{W8A8}$ loss, and leads all four $252\mathrm{M}$ OOD corpora; forensics trace BoolQ drops to prior calibration, leaving $252\mathrm{M}$ LAMBADA tails and high-LR PPL trade-offs open.
\end{itemize}

\section{Two Orthogonal Preconditioning Axes}
\label{sec:theory}

For hidden matrix $W\in\mathbb{R}^{m\times n}$ with Nesterov momentum lookahead $M_t$, Muon \citep{jordan2024muon} applies $K=5$ quintic Newton-Schulz iterations $\mathrm{NS}_5(M_t)$ from $X_0 = M_t / (\|M_t\|_F + \epsilon_{\text{ns}})$ (transposed if $m>n$):
\begin{equation}
  X_{k+1} = a X_k + (b A_k + c A_k^2) X_k, \qquad A_k = X_k X_k^\top,
  \label{eq:ns5}
\end{equation}
with $(a,b,c) = (3.4445, -4.7750, 2.0315)$ and Moonlight aspect scaling $W_t = (1-\eta\lambda)W_{t-1} - \eta\cdot 0.2\sqrt{\max(m,n)}\mathrm{NS}_5(M_t)$ \citep{liu2025moonlight}. Vocabulary matrices $W_{\text{emb}}\in\mathbb{R}^{V\times d}$ ($V=50{,}257$), however, receive highly non-uniform updates ($43.7\%$ top-$100$ vs.\ $4.0\%$ ranks $20\mathrm{k}{+}$ in FineWeb-Edu).

\begin{figure*}[t]
  \centering
  \includegraphics[width=0.88\textwidth]{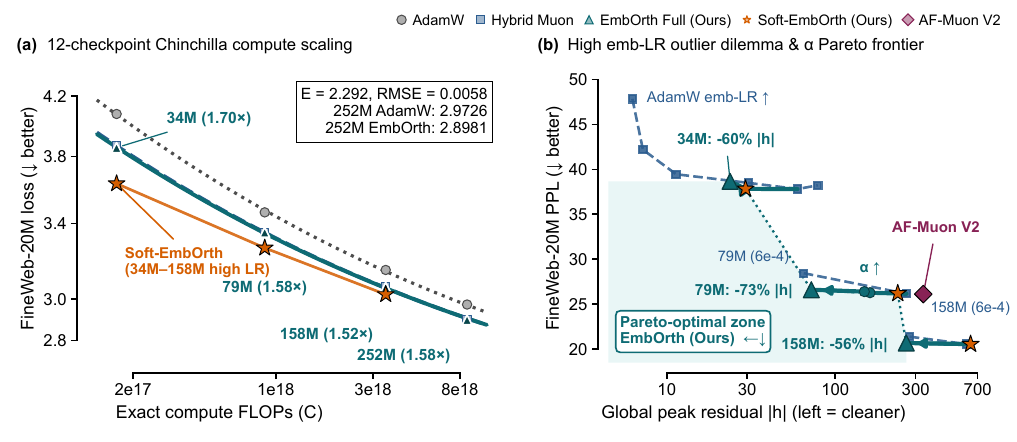}
  \caption{Chinchilla scaling and high-LR Pareto frontier. \textbf{(a)} FineWeb-20M loss vs.\ exact FLOPs ($34\mathrm{M}$--$252\mathrm{M}$): Hybrid Muon drives $1.49\times$--$1.65\times$ gains over AdamW, matched by EmbOrth (Ours), while Soft-EmbOrth lowers loss further. \textbf{(b)} Perplexity vs.\ peak activation: AdamW and AF-Muon V2 spike, whereas EmbOrth traces the shaded Pareto-optimal zone.}
  \label{fig:scaling}
\end{figure*}

\subsection{Theorem 2.1: Rank-1 Softmax Skew vs.\ Polar Conditioning}
\label{sec:thm_skew}

\begin{theorem}[Sign-Orthogonalizing vs.\ Rank-1 Softmax Skew]
\label{thm:rank1_skew}
Consider an output logit matrix $W\in\mathbb{R}^{V\times d}$ under cross-entropy on batch $(h_t, y_t)_{t=1}^B$ with hidden mean $\bar{h} = \frac{1}{B}\sum_t h_t$, residual deviations $\delta h_t = h_t - \bar{h}$, and output probabilities $p_t = \mathrm{softmax}(W h_t)$. Let $\mathcal{R}\subset\{1,\dots,V\}$ be tokens never appearing as positive targets ($y_t\notin\mathcal{R}$), and define row means $\bar{p}_v = \frac{1}{B}\sum_t p_{t,v}$. Then:
\begin{enumerate}
  \item \textbf{Shared rank-$1$ negative gradient:} For every $v\in\mathcal{R}$, the mean gradient row $g_v = \frac{1}{B}\sum_t p_{t,v} h_t$ satisfies $\|g_v - \bar{p}_v \bar{h}\|_2 \le \bar{p}_v \max_t \|\delta h_t\|_2$. Stacking over $\mathcal{R}$ yields $G_{\mathcal{R}} = \bar{p}_{\mathcal{R}}\bar{h}^\top + E_{\mathcal{R}}$ with $\sigma_1(G_{\mathcal{R}}) \ge \|\bar{p}_{\mathcal{R}}\|_2 \|\bar{h}\|_2 - \|E_{\mathcal{R}}\|_2$.
  \item \textbf{AdamW sign projection:} If coordinate-wise EMA scales obey $m_{t,v} \approx (1-\beta_1)\tau_1 g_v$ and $\sqrt{\hat{v}_{t,v}} \approx \sqrt{1-\beta_2}\tau_2 |g_v|$ along shared negative rows with $\bar{p}_v \|\bar{h}\|_2 \gg \epsilon$, diagonal preconditioning equalizes row norms across frequencies while mapping rare negative-only rows toward the rank-$1$ outer product $\mathbf{1}_{|\mathcal{R}|}\,\mathrm{sign}(\bar{h})^\top$.
  \item \textbf{Transposed polar orthogonalization:} Applying $\mathrm{NS}_K$ to $\Delta_{\mathrm{Adam}}^\top \in \mathbb{R}^{d\times V}$ with right polar limit $U_{\star} = \Delta_{\mathrm{Adam}}(\Delta_{\mathrm{Adam}}^\top \Delta_{\mathrm{Adam}})^{-1/2}$ projects all singular modes toward equal energy ($U_\star^\top U_\star = I_d$), annihilating both $\bar{h}$ and $\mathrm{sign}(\bar{h})$ dominance while keeping row-scale adaptivity upstream of $\mathrm{NS}_K$.
\end{enumerate}
\end{theorem}

\begin{table*}[t]
\centering
\caption{Complete $12$-checkpoint Chinchilla scaling ladder ($D \approx 20N$, $34.3\mathrm{M}\to 251.8\mathrm{M}$ parameters, $52.3\times$ FLOPs) with shared $\eta_{\text{emb}} = 6\times 10^{-4}$ ($\eta_{\text{Muon}}=1.2\times 10^{-3}$ on 2D hidden weights). Lower is better for loss, perplexity, $\rho_{\mathrm{FR}} = \lambda_1/\lambda_{\text{med}}$, global residual peak $|h|$ (max over all $L$ post-block layers, $16$ val sequences; distinct from final-layer pre-norm $|x_L|$ in Table~\ref{tab:app_fisher}), and static $\mathrm{W8A8}$ rise; higher is better for accuracy and Stable Rank $\mathrm{SR}$. Bold = best, underline = second best per scale.}
\label{tab:scaling}
\small
\resizebox{\textwidth}{!}{%
\begin{tabular}{@{}llcccccccccc@{}}
\toprule
Scale (Emb\%) & Method & \makecell[c]{FW-20M\\Loss} & \makecell[c]{FW-20M\\PPL} & \makecell[c]{WT-103\\PPL} & \makecell[c]{HellaSwag\\acc\textsubscript{norm}} & \makecell[c]{LAMBADA\\PPL} & \makecell[c]{ARC-E\\acc\textsubscript{norm}} & \makecell[c]{Emb\\SR} & \makecell[c]{$\rho_{\mathrm{FR}}$\\($\lambda_1/\lambda_{\text{med}}$)} & \makecell[c]{Global\\Peak $|h|$} & \makecell[c]{Static\\W8A8} \\
\midrule
 & AdamW & 4.0776 & 59.00 & 122.80 & 24.92 & 11951.9 & 31.27 & 2.90 & 198.7 & \textbf{1.9} & \textbf{+1.13\%} \\
 & Hybrid Muon & \underline{3.8680} & \underline{47.85} & \textbf{91.47} & \underline{25.32} & \textbf{3102.1} & \textbf{34.30} & \underline{3.14} & \underline{190.0} & \underline{6.2} & \underline{+1.21\%} \\
\multirow{-3}{*}{\makecell[l]{R1: 34.27M\\(56.4\%)}} & Muon + EmbOrth & \textbf{3.8563} & \textbf{47.29} & \underline{92.70} & \textbf{25.74} & \underline{3425.2} & \underline{33.38} & \textbf{57.97} & \textbf{52.1} & 11.3 & +1.61\% \\
\cmidrule{1-12}
 & AdamW & 3.4636 & 31.93 & 54.64 & 26.44 & 1264.9 & 40.70 & 3.48 & \underline{177.6} & \textbf{25.4} & +6.84\% \\
 & Hybrid Muon & \textbf{3.3478} & \textbf{28.44} & \textbf{46.28} & \underline{26.96} & \textbf{919.9} & \underline{41.33} & \underline{3.70} & 203.4 & \underline{65.0} & \underline{+3.82\%} \\
\multirow{-3}{*}{\makecell[l]{R2: 79.42M\\(36.5\%)}} & Muon + EmbOrth & \underline{3.3508} & \underline{28.52} & \underline{46.84} & \textbf{27.56} & \underline{971.5} & \textbf{41.75} & \textbf{46.42} & \textbf{53.0} & 71.2 & \textbf{+2.88\%} \\
\cmidrule{1-12}
 & AdamW & 3.1480 & 23.29 & 36.07 & 29.20 & 578.8 & 45.08 & 3.33 & \underline{212.6} & \textbf{155.4} & +10.45\% \\
 & Hybrid Muon & \underline{3.0621} & \underline{21.37} & \textbf{31.73} & \underline{30.03} & \underline{414.3} & \textbf{46.93} & \underline{3.54} & 265.4 & 276.5 & \textbf{+7.21\%} \\
\multirow{-3}{*}{\makecell[l]{R3: 158.20M\\(24.4\%)}} & Muon + EmbOrth & \textbf{3.0587} & \textbf{21.30} & \underline{32.68} & \textbf{30.62} & \textbf{367.1} & \underline{46.55} & \textbf{37.35} & \textbf{53.2} & \underline{213.9} & \underline{+10.11\%} \\
\cmidrule{1-12}
 & AdamW & 2.9726 & 19.54 & 28.31 & 32.04 & 249.0 & 46.89 & 3.56 & \underline{242.4} & \underline{692.9} & +31.92\% \\
 & Hybrid Muon & \underline{2.9006} & \underline{18.18} & \underline{25.72} & \textbf{34.36} & \textbf{178.1} & \textbf{50.00} & \underline{3.60} & 317.9 & 790.0 & \underline{+15.98\%} \\
\multirow{-3}{*}{\makecell[l]{R4: 251.82M\\(19.2\%)}} & Muon + EmbOrth & \textbf{2.8981} & \textbf{18.14} & \textbf{25.69} & \underline{34.18} & \underline{216.1} & \underline{49.87} & \textbf{32.03} & \textbf{54.4} & \textbf{383.4} & \textbf{+13.17\%} \\
\bottomrule
\end{tabular}%
}
\end{table*}

Proof appears in Appendix~\ref{app:proofs}. Table~\ref{tab:app_thm1_grad} and Appendix~\ref{app:forensics} verify all three claims at $79\mathrm{M}$ (step $1{,}500$, $n=28{,}036$ rare negative-only rows): the mean gradient shows $105\times$ raw row-norm disparity ($0.0042\to 0.00004$) and aligns strongly with $\bar{h}$ ($|\cos|=0.6192$--$0.7707$, $\mathrm{SR}=1.67$--$2.13$). Under a counterfactual AdamW step on the conditioned checkpoint (the $1\to 0$ switch origin), rare-row norms equalize ($20\mathrm{k}{+}$ share $4.26\%\to 65.60\%$) while locking onto $\mathrm{sign}(\bar{h})$ ($|\cos|=0.7337$, $55.5\%$ energy, $\mathrm{SR}=1.45$); even on the already-collapsed Hybrid Muon trajectory (Table~\ref{tab:app_thm1_grad}), AdamW raises $20\mathrm{k}{+}$ share ($4.14\%\to 62.38\%$) and $\mathrm{sign}(\bar{h})$ cosine ($0.1336\to 0.2088$). Transposed $\mathrm{NS}_5$ lifts update $\mathrm{SR}$ to $300.7$--$338.4$ and suppresses $\mathrm{sign}(\bar{h})$ alignment ($|\cos|=0.0412$--$0.0704$, $<0.5\%$ energy).

\subsection{The EmbOrth Instantiation and Properties}
\label{sec:emborth_method}

Let $g_t = \nabla_{W_{\text{emb}}}\mathcal{L}_t \in \mathbb{R}^{V\times d}$. \textbf{EmbOrth} (\Cref{alg:emborth}, Appendix~\ref{app:arch}) updates AdamW moments $m_t = \beta_1 m_{t-1} + (1 - \beta_1) g_t$ and $v_t = \beta_2 v_{t-1} + (1 - \beta_2) g_t^{\odot 2}$ with $(\beta_1,\beta_2,\epsilon)=(0.9,0.95,10^{-8})$ (reusing existing buffers), forming $\Delta_{\text{Adam}} = \hat{m}_t / (\sqrt{\hat{v}_t} + \epsilon)$ and the transposed polar update:
\begin{align}
  U_{\text{orth}} &= \mathrm{NS}_5\!\left(\Delta_{\text{Adam}}^\top\right)^\top, \label{eq:transposed_ns} \\
  \widehat{U}_{\text{orth}} &= U_{\text{orth}} \cdot \frac{\mathrm{RMS}(\Delta_{\text{Adam}})}{\max(\mathrm{RMS}(U_{\text{orth}}), 10^{-8})}, \label{eq:rms_orth}
\end{align}
followed by convex $\alpha$-blending and RMS calibration:
\begin{equation}
  \Delta_{\text{final}} = \widetilde{U}_{\alpha} \cdot \frac{\mathrm{RMS}(\Delta_{\text{Adam}})}{\max(\mathrm{RMS}(\widetilde{U}_{\alpha}), 10^{-8})}, \label{eq:rms_final}
\end{equation}
where $\widetilde{U}_{\alpha} = \alpha \widehat{U}_{\text{orth}} + (1-\alpha)\Delta_{\text{Adam}}$, $\mathrm{RMS}(M)=\|M\|_F/\sqrt{Vd}$, and $W_{\text{emb}}^{(t)}=(1-\eta_{\text{emb}}\lambda)W_{\text{emb}}^{(t-1)} - \eta_{\text{emb}}\Delta_{\text{final}}$.

\begin{proposition}[Complexity, Magnitude Parity, and Polar Action]
\label{prop:emborth}
For $W_{\text{emb}} \in \mathbb{R}^{V \times d}$ ($V > d$) and $K=5$: (1)~transposed $\mathrm{NS}_5$ in $U_{\text{orth}}$ uses $5(4 V d^2 + 2 d^3) = \mathcal{O}(K V d^2)$ FLOPs ($0.104\%$--$0.117\%$ of step compute at $524{,}288$ tokens) and $\mathcal{O}(V d + d^2)$ transient memory; (2)~$\|\Delta_{\text{final}}\|_F = \|\Delta_{\text{Adam}}\|_F$ whenever $\|\widetilde{U}_\alpha\|_F>0$; (3)~$\mathrm{NS}_5$ maps singular values $\sigma_i \mapsto p^{\circ 5}(\sigma_i)$ ($p(x)=ax+bx^3+cx^5$), flattening nonzero modes while keeping singular vectors intact.
\end{proposition}

\begin{remark}[Scale-Invariant Bias Folding]
\label{rem:bias_fold}
Feeding $m_t/(\sqrt{\hat{v}_t}+\epsilon)=(1-\beta_1^t)\Delta_{\text{Adam}}$ into $\mathrm{NS}_K$ while folding $(1-\beta_1^t)^{-1}$ into $\eta_{\text{emb}}$ yields an identical update by degree-$0$ Frobenius scaling in $\mathrm{NS}_K$ and degree-$1$ homogeneity of~\eqref{eq:rms_final}.
\end{remark}

\section{Pullback Geometry and the Bulk-vs.-Crest Law}
\label{sec:fisher}

\begin{table*}[t]
\centering
\caption{Cross-scale embedding LR and $\alpha$-blend frontier under Hybrid Muon ($\eta_{\text{Muon}}=1.2\times 10^{-3}$, matched RMS update scale; Dyn.\ / St.\ $\mathrm{W8A8}$: dynamic/static PPL rise \%). Raising $\eta_{\text{emb}}$ lowers PPL yet inflates global peak $|h|$ and PTQ loss unless tempered by $\alpha$-blended orthogonalization: at $158\mathrm{M}$ ($4.8\times 10^{-3}$), $\alpha=0.5$ leads FW-20M and WT-103 while $\alpha=1.0$ leads LAMBADA ($294.3$), $\mathrm{SR}$ ($20.05$), $\rho_{\mathrm{FR}}$ ($27.4$), and peak $|h|$ ($263.86$). Bold = best, underline = second best per scale (omitted when $<3$ valid methods or tied for first).}
\label{tab:highlr}
\small
\resizebox{\textwidth}{!}{%
\begin{tabular}{@{}lllcccccccccc@{}}
\toprule
Scale & Configuration & Blend & \makecell[c]{FW-20M\\PPL} & \makecell[c]{WT-103\\PPL} & \makecell[c]{LAMBADA\\PPL} & \makecell[c]{ARC-E\\acc\textsubscript{norm}} & \makecell[c]{Wino\\acc} & \makecell[c]{Emb\\SR} & \makecell[c]{$\rho_{\mathrm{FR}}$\\($\lambda_1/\lambda_{\text{med}}$)} & \makecell[c]{Global\\Peak $|h|$} & \makecell[c]{Pos-0\\Sink} & \makecell[c]{Dyn.\ / St.\\W8A8 (\%)} \\
\midrule
 & Baseline ($6\times 10^{-4}$) & $\alpha=0$ & 47.85 & 91.47 & 3102.1 & 34.30 & \textbf{53.27} & 3.14 & 190.0 & \textbf{6.25} & \underline{0.67\%} & \textbf{+1.75} / +1.21 \\
 & AdamW-emb ($9.6\times 10^{-3}$) & $\alpha=0$ & \textbf{37.81} & \underline{70.14} & \underline{1329.7} & \textbf{37.46} & \underline{52.01} & 5.62 & 68.5 & 59.70 & 1.02\% & +2.67 / --- \\
 & AdamW-emb ($19.2\times 10^{-3}$) & $\alpha=0$ & 38.22 & 78.92 & 1618.3 & \textbf{37.46} & 51.54 & \underline{13.12} & \underline{33.5} & 78.81 & 0.95\% & +4.47 / --- \\
 & Soft-EmbOrth ($9.6\times 10^{-3}$) & $\alpha=0.5$ & \underline{37.83} & \textbf{69.25} & \textbf{1327.3} & 37.29 & 50.59 & 8.00 & 57.1 & 29.34 & 0.82\% & +2.41 / --- \\
\multirow{-5}{*}{34M (1.3k)} & Full EmbOrth ($9.6\times 10^{-3}$) & $\alpha=1.0$ & 38.67 & 75.85 & 1535.0 & 37.20 & \underline{52.01} & \textbf{35.47} & \textbf{17.7} & \underline{23.77} & \textbf{0.56\%} & \underline{+2.22} / --- \\
\cmidrule{1-13}
 & Baseline ($6\times 10^{-4}$) & $\alpha=0$ & 28.44 & 46.28 & 919.9 & 41.33 & \underline{51.93} & 3.70 & 203.4 & \textbf{64.96} & \textbf{1.21\%} & \textbf{+3.63} / \textbf{+3.82} \\
 & AdamW-emb ($4.8\times 10^{-3}$) & $\alpha=0$ & \textbf{26.15} & \textbf{43.32} & \underline{671.9} & 41.84 & 51.85 & 5.25 & 123.9 & 264.80 & 2.85\% & +7.52 / \underline{+6.89} \\
 & Soft-EmbOrth ($4.8\times 10^{-3}$) & $\alpha=0.5$ & \underline{26.18} & \underline{43.44} & \textbf{613.9} & \underline{42.76} & 51.46 & \underline{7.01} & \underline{85.3} & 234.96 & 2.15\% & +8.44 / +9.88 \\
\multirow{-4}{*}{79M (3.0k)} & Full EmbOrth ($4.8\times 10^{-3}$) & $\alpha=1.0$ & 26.60 & 44.47 & 694.0 & \textbf{42.80} & \textbf{54.14} & \textbf{31.01} & \textbf{23.7} & \underline{72.09} & \underline{1.44\%} & \underline{+6.23} / +9.60 \\
\cmidrule{1-13}
 & Baseline ($6\times 10^{-4}$) & $\alpha=0$ & 21.37 & 31.73 & 414.3 & \textbf{46.93} & \underline{51.62} & 3.54 & 265.4 & \underline{276.50} & \textbf{2.45\%} & \textbf{+6.74} / \textbf{+7.21} \\
 & AdamW-emb ($4.8\times 10^{-3}$) & $\alpha=0$ & \underline{20.55} & \underline{31.01} & \underline{316.8} & 46.63 & \textbf{51.78} & \underline{8.55} & 115.4 & 602.99 & \underline{2.63\%} & \underline{+7.63} / +9.62 \\
 & Soft-EmbOrth ($4.8\times 10^{-3}$) & $\alpha=0.5$ & \textbf{20.54} & \textbf{30.80} & 349.8 & 45.58 & 51.22 & 7.23 & \underline{113.0} & 635.70 & 3.32\% & +7.65 / \underline{+7.44} \\
\multirow{-4}{*}{158M (6.0k)} & Full EmbOrth ($4.8\times 10^{-3}$) & $\alpha=1.0$ & 20.67 & 31.95 & \textbf{294.3} & \underline{46.67} & 51.54 & \textbf{20.05} & \textbf{27.4} & \textbf{263.86} & 3.54\% & +9.66 / +10.65 \\
\bottomrule
\end{tabular}%
}
\end{table*}

\begin{table*}[t]
\centering
\caption{Local adaptivity versus global geometric conditioning at $79.42\mathrm{M}$ ($1.573\mathrm{B}$ tokens). \textbf{Panel A} contrasts pure-local AdamW, $2\times 2$ factorial AdamW+EmbOrth, Hybrid Muon, and AdamW-free AF-Muon V2: AF-Muon V2 matches low-LR FineWeb-20M perplexity only at the cost of persistent spectral collapse ($\mathrm{SR}=3.84$), $5.1\times$ row-norm bloat, $333.2$ residual peaks, and $9.4\times$ slower embedding steps ($108.08$ vs.\ $11.55$\,ms on A100). \textbf{Panel B} reports the controlled iso-LR, iso-RMS $\alpha$ dose-response and $3$-seed stability (\texttt{seeds 42/123/777}) at $\eta_{\text{emb}}=4.8\times 10^{-3}$. Bold = best, underline = second best per panel (among deterministic \texttt{seed=42} rows in Panel B).}
\label{tab:complementarity}
\scriptsize
\renewcommand{\arraystretch}{0.95}
\resizebox{\textwidth}{!}{%
\begin{tabular}{@{}lcccccccccc@{}}
\toprule
Configuration & \makecell[c]{FW-20M\\PPL} & \makecell[c]{WT-103\\PPL} & \makecell[c]{LAMBADA\\PPL} & \makecell[c]{Wino\\acc} & \makecell[c]{Emb\\SR} & \makecell[c]{Row\\$\|w\|_2$} & \makecell[c]{$\rho_{\mathrm{FR}}$\\($\lambda_1/\lambda_{\text{med}}$)} & \makecell[c]{Global\\Peak $|h|$} & \makecell[c]{Static\\W8A8} & \makecell[c]{Emb Step\\ms (A100)} \\
\midrule
\multicolumn{11}{@{}l@{}}{\textbf{Panel A. Local vs.\ Global Baselines and $2\times 2$ Factorial at $79\mathrm{M}$ ($1.573\mathrm{B}$ tokens, \texttt{seed=42})}} \\
AdamW + AdamW ($6\times 10^{-4}$) & 31.93 & 54.64 & 1264.9 & \textbf{52.49} & 3.48 & \underline{0.96} & 177.6 & \textbf{25.4} & +6.84\% & \textbf{0.56} \\
AdamW + EmbOrth ($6\times 10^{-4}$, $2\times 2$) & 31.59 & 54.17 & 1339.4 & \underline{52.09} & \textbf{47.15} & 1.08 & \textbf{44.2} & \underline{26.0} & +11.66\% & 11.55 \\
Hybrid Muon ($6\times 10^{-4}$) & 28.44 & 46.28 & 919.9 & 51.93 & 3.70 & \textbf{0.96} & 203.4 & 65.0 & +3.82\% & \underline{4.21} \\
Muon + EmbOrth ($6\times 10^{-4}$) & 28.52 & 46.84 & 971.5 & 50.04 & \underline{46.42} & 1.06 & \underline{53.0} & 71.2 & \textbf{+2.88\%} & 11.55 \\
AF-Muon V2 (def $1.04\times 10^{-3}$) & \textbf{26.11} & \underline{45.56} & \textbf{619.0} & 49.33 & 3.84 & 4.89 & 171.6 & 333.2 & \underline{+3.41\%} & 108.08 \\
AF-Muon V2 (hi $3.125\times 10^{-3}$) & 26.98 & 52.30 & 755.0 & 51.62 & 4.31 & 14.94 & 98.9 & 1128.8 & +10.57\% & 108.08 \\
Hybrid Muon ($4.8\times 10^{-3}$, $\alpha=0$) & \underline{26.15} & \textbf{43.32} & \underline{671.9} & 51.85 & 5.25 & 2.27 & 123.9 & 264.8 & +6.89\% & \underline{4.21} \\
\cmidrule{1-11}
\multicolumn{11}{@{}l@{}}{\textbf{Panel B. Iso-LR, Iso-RMS $\alpha$ Dose-Response and $3$-Seed Verification at $79\mathrm{M}$ ($\eta_{\text{emb}}=4.8\times 10^{-3}$)}} \\
$\alpha=0.0$ (AdamW-emb, s42) & \textbf{26.15} & 43.32 & 671.9 & 51.85 & 5.25 & \textbf{2.27} & 123.9 & 264.8 & \textbf{+6.89\%} & \textbf{4.21} \\
$\alpha=0.50$ (Soft-EmbOrth, s42) & \underline{26.18} & 43.44 & \underline{613.9} & 51.46 & 7.01 & \underline{2.29} & 85.3 & 235.0 & +9.88\% & \underline{11.55} \\
$\alpha=0.75$ (s42) & 26.27 & \underline{43.25} & \textbf{602.1} & \underline{52.41} & 11.07 & 2.30 & 54.9 & 160.8 & +10.88\% & \underline{11.55} \\
$\alpha=0.90$ (s42) & 26.39 & \textbf{43.13} & 682.9 & 49.49 & \underline{16.01} & 2.37 & \underline{39.6} & \underline{148.8} & +11.17\% & \underline{11.55} \\
$\alpha=1.00$ (Full EmbOrth, s42) & 26.60 & 44.47 & 694.0 & \textbf{54.14} & \textbf{31.01} & 2.68 & \textbf{23.7} & \textbf{72.1} & \underline{+9.60\%} & \underline{11.55} \\
\cmidrule{1-11}
$\alpha=0.0$ ($3$-seed $\mu\pm\sigma$) & $26.14\pm0.03$ & $43.04\pm0.49$ & $680.9\pm11.2$ & $51.49\pm0.64$ & $5.19\pm0.06$ & $2.27\pm0.00$ & $123.7\pm0.3$ & $260.2\pm20.9$ & $+9.71\pm3.63\%$ & 4.21 \\
$\alpha=1.0$ ($3$-seed $\mu\pm\sigma$) & $26.53\pm0.06$ & $45.22\pm0.69$ & $746.1\pm47.3$ & $52.91\pm1.11$ & $30.00\pm1.42$ & $2.68\pm0.01$ & $23.5\pm0.4$ & $69.8\pm2.1$ & $+7.85\pm2.89\%$ & 11.55 \\
\bottomrule
\end{tabular}%
}
\end{table*}

Extrinsic embedding metrics (Stable Rank $\mathrm{SR}=\|W_{\text{emb}}\|_F^2/\sigma_1^2$ and mean cosine) omit downstream probabilities $p(\cdot\mid h)=\mathrm{softmax}(W_{\text{emb}}h)$. Following Metric Similarity Analysis (MSA, \citealt{caycogajic2026msa}), pulling back the simplex Fisher-Rao metric $G_{\text{FR}}(h) = J_h^\top F_{p(h)} J_h$ yields
\begin{equation}
  G_{\text{FR}}(h) = W_{\text{emb}}^\top \big(\mathrm{diag}(p) - pp^\top\big) W_{\text{emb}}.
  \label{eq:fisher_pullback}
\end{equation}
We compute $\bar{G}_{\text{FR}} = \frac{1}{N}\sum_{t=1}^N G_{\text{FR}}(h_t)$ exactly in float64 across all $V$ logits. Because softmax shift invariance ($\mathrm{softmax}(z+c\mathbf{1}_V)=\mathrm{softmax}(z)$) creates a near-nullspace along $\mathbf{1}_V$, raw $\lambda_1/\lambda_{\min}$ is ill-posed; we track the \emph{top-to-median spectral ratio} $\rho_{\mathrm{FR}}=\lambda_1/\lambda_{\text{med}}$, low-quantile ratios $\lambda_1/\lambda_{p10}$, Shannon effective rank $\exp(-\sum_i q_i \log q_i)$ ($q_i=\lambda_i/\sum_j\lambda_j$), and MSA affine-invariant SPD distance $d_{\mathrm{AI}}(A,B)=\sqrt{\frac{1}{d}\sum_i(\log \mu_i)^2}$ on regularized $(A_\epsilon,B_\epsilon)$ \citep{caycogajic2026msa}.

\begin{proposition}[Bulk Isotropy vs.\ Pullback Crest Control]
\label{prop:bulk_crest}
Let $h_t = W_{\text{norm}} \odot (x_t / \mathrm{RMS}(x_t))$ be post-RMSNorm residual states entering logits. Logit sensitivity satisfies $\mathbb{E}_{p_t}[\|w_v - \mu_t\|_2^2] = \mathrm{tr}(G_{\mathrm{FR}}(h_t))$ and $\max_{\|u\|_2=1} u^\top \bar{G}_{\mathrm{FR}} u = \lambda_1(\bar{G}_{\mathrm{FR}})$. Defining the pre-norm \emph{crest} $\kappa_{\text{crest}} = \max_{t,j}|x_{t,j}| / \frac{1}{N}\sum_t\|x_t\|_2$, high bulk $\mathrm{SR}$ does not bound $\lambda_1(\bar{G}_{\mathrm{FR}})$ independently of Frobenius norm $\|W_{\text{emb}}\|_F$: standard-LR conditioning can raise $\|W_{\text{emb}}\|_F$ and leave $\lambda_1(\bar{G}_{\mathrm{FR}})$ near baseline even at $\mathrm{SR}>30$. Instead, once training enters the outlier regime ($\max|h|\ge 20$), $\kappa_{\text{crest}}$ tracks the dominant pullback eigenvalue $\lambda_1(\bar{G}_{\mathrm{FR}})$.
\end{proposition}

Empirically across $33$ profiled checkpoints (Figure~\ref{fig:tot_causal_phase}c, Appendix~\ref{app:proofs}), bulk $\log\mathrm{SR}$ anti-correlates weakly with $\log\max|x|$ ($r=-0.244$, $\rho_s=-0.218$), explaining the $34\mathrm{M}/79\mathrm{M}$ standard-LR counterexamples ($\mathrm{SR}=57.97/46.42$ with $+9.4\%/+10.8\%$ $\|W_{\text{emb}}\|_F$ and $\max|h|$ rising $6.2\to 11.3$ and $65.0\to 71.2$). By contrast, $\log\lambda_1(\bar{G}_{\mathrm{FR}})$ predicts $\log\kappa_{\text{crest}}$ at $r=0.648$ ($\rho_s=0.676$) overall ($n=33$) and \textbf{$r=0.730$, $\rho_s=0.801$} across the outlier regime ($\max|h|\ge 20$, $n=26$), while $\log\kappa_{\text{crest}}$ links directly to static $\mathrm{W8A8}$ error ($r=0.540$, $n=25$).

\section{Chinchilla Scaling and High-LR Complementarity}
\label{sec:scaling}

\subsection{Chinchilla-Optimal Scaling and Zero-State Cost}
\label{sec:scaling_sub}

\begin{figure*}[t]
  \centering
  \includegraphics[width=\textwidth]{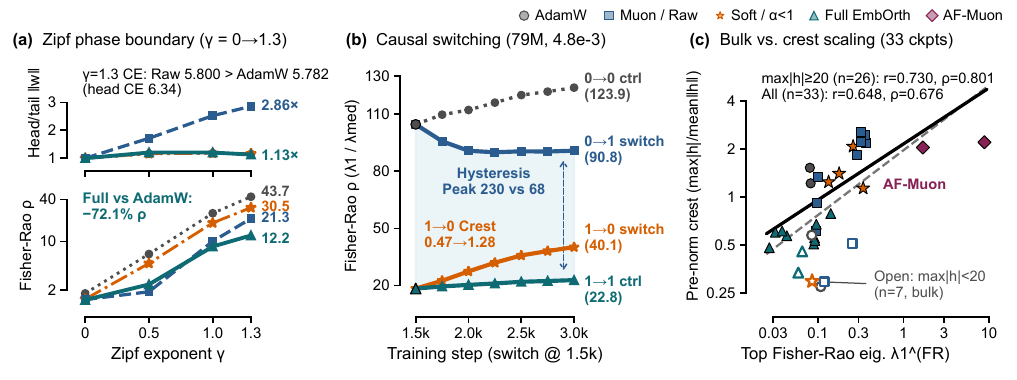}
  \caption{Phase boundaries, causal switching, and Bulk-vs.-Crest scaling. \textbf{(a)} Synthetic Zipf sweep ($\gamma=0\to 1.3$): raw Muon bloats head/tail norms ($2.86\times$) and loses to AdamW at $\gamma=1.3$, whereas Full EmbOrth preserves balance ($1.13\times$) and cuts $\rho_{\mathrm{FR}}$ $-72.1\%$. \textbf{(b)} $79\mathrm{M}$ switching (step $1{,}500\to 3{,}000$): $1\to 0$ doubles $\rho_{\mathrm{FR}}$ ($18.4\to 40.1$) and triples crest, while $0\to 1$ shows hysteresis (Peak $230$ vs.\ $68$). \textbf{(c)} Across $33$ checkpoints, $\lambda_1^{(\mathrm{FR})}$ predicts crest ($r=0.730, \rho_s=0.801$ for $\max|h|\ge 20$).}
  \label{fig:tot_causal_phase}
\end{figure*}

All models use a LLaMA-style causal decoder (\citealt{touvron2023llama}; $3{:}1$ GQA, \citealt{ainslie2023gqa}; QK-Norm; RoPE $\theta=10{,}000$, \citealt{su2024roformer}; SwiGLU, \citealt{shazeer2020glu}; RMSNorm, \citealt{zhang2019rmsnorm}; tied GPT-2 BPE embeddings $V=50{,}257$, padded to $50{,}304$, $T=1024$) trained for Chinchilla-optimal budgets ($D/N\approx 20\times$, \citealt{hoffmann2022chinchilla}) across four rungs ($52.3\times$ FLOP span on FineWeb-Edu, \citealt{penedo2024fineweb}): \textbf{R1} ($34.27\mathrm{M}$, $0.682\mathrm{B}$), \textbf{R2} ($79.42\mathrm{M}$, $1.573\mathrm{B}$), \textbf{R3} ($158.20\mathrm{M}$, $3.146\mathrm{B}$), and \textbf{R4} ($251.82\mathrm{M}$, $5.033\mathrm{B}$; Appendix~\ref{app:arch}). Runs share \texttt{seed=42}, deterministic data order, \texttt{bfloat16}, batch $524{,}288$ tokens, weight decay $0.1$, clip $1.0$, and cosine schedule ($\eta_{\text{emb}}=6\times 10^{-4}$, $\eta_{\text{Muon}}=1.2\times 10^{-3}$). We evaluate FineWeb-20M, WikiText-103 \citep{merity2017wikitext}, HellaSwag \citep{zellers2019hellaswag}, LAMBADA \citep{paperno2016lambada}, ARC-Easy \citep{clark2018arc}, WinoGrande \citep{sakaguchi2021winogrande}, and eight expanded benchmarks (Appendix~\ref{app:extra_eval}).

Table~\ref{tab:scaling} and Figure~\ref{fig:scaling}a report all $12$ runs ($L(C)=E+AC^{-\alpha}$ joint fit $E=2.2919$, $\mathrm{RMSE}=0.00583$\,nats, $R^2\ge 0.99965$). Hybrid Muon drives $1.49\times$--$1.65\times$ iso-loss compute gains over AdamW ($1.52\times$--$1.70\times$ with EmbOrth). At $\eta_{\text{emb}}=6\times 10^{-4}$, EmbOrth ties or nudges perplexity ($34\mathrm{M}$ $47.29$ vs.\ $47.85$; $252\mathrm{M}$ FW $2.8981$ vs.\ $2.9006$, WT-103 $25.69$ vs.\ $25.72$, WinoGrande $51.30\%$ vs.\ $51.22\%$), leads all OOD corpora ($\mathrm{C4}$ $28.16$, $\mathrm{WT}$-$2$ $41.09$, $\mathrm{PG}$-$19$ $35.78$) and $\mathrm{PIQA}$ ($66.32\%$, Table~\ref{tab:app_extra_eval}), while trailing on $252\mathrm{M}$ LAMBADA ($216.1$ vs.\ $178.1$) and uncalibrated BoolQ ($56.76\%$ vs.\ $61.19\%$). In $100$-step CUDA-event timing on A100 (\texttt{micro\_bs=8}, Table~\ref{tab:overhead}), EmbOrth adds $+4.2$--$+13.3$\,ms to \texttt{opt\_emb} ($9.4\times$ faster than AF-Muon V2 at $79\mathrm{M}$) and $0.0$\,MB persistent state, amortizing over $8$--$16\times$ gradient accumulation to $<0.5\%$ step time.

\subsection{High-LR Frontier, Factorials, and Multi-Seed Stability}
\label{sec:complementarity}

Raising $\eta_{\text{emb}}$ under pure AdamW ($\alpha=0$) lowers FW-20M perplexity ($47.85\to 37.81$ at $34\mathrm{M}$; $28.44\to 26.15$ at $79\mathrm{M}$; $21.37\to 20.55$ at $158\mathrm{M}$, Table~\ref{tab:highlr}) while collapsing $\mathrm{SR}\le 8.55$ and exploding global $|h|$ $4.1\times$--$9.6\times$ ($6.25\to 59.70$, $64.96\to 264.80$, $276.50\to 602.99$). Iso-LR $\alpha$-blending traces a Pareto frontier leftward (Figure~\ref{fig:scaling}b): at $158\mathrm{M}$, $\alpha=0.5$ wins FW-20M ($20.54$), WT-103 ($30.80$), OBQA ($32.60\%$), ARC-C ($26.45\%$), and static $\mathrm{W8A8}$ ($+7.44\%$), while $\alpha=1.0$ wins LAMBADA ($294.3$) and $\mathrm{SciQ}$ ($68.80\%$), cutting $\rho_{\mathrm{FR}}=27.4$ ($-76.3\%$) and $|h|=263.86$ ($-56.2\%$, trading $+0.12$ FW PPL).

Table~\ref{tab:complementarity} evaluates $79.42\mathrm{M}$ ($1.573\mathrm{B}$ tokens) controls:
\textbf{(1)~AF-Muon V2} \citep{afmuon2026} ($1.04\times 10^{-3}$) matches low FW PPL ($26.11$) yet stays collapsed ($\mathrm{SR}=3.84$, $\rho_{\mathrm{FR}}=171.6$) with $5.1\times$ row-norm bloat, $|h|=333.2$, and $9.4\times$ slower embedding steps (high-LR $3.125\times 10^{-3}$ worsens to $|h|=1128.8$).
\textbf{(2)~$2\times 2$ factorial:} AdamW hidden + EmbOrth lifts $\mathrm{SR}$ to $57.32$ ($34\mathrm{M}$) and $47.15$ ($79\mathrm{M}$, $\rho_{\mathrm{FR}}=44.2$ vs.\ $177.6$, FW $31.59$ vs.\ $31.93$), working independently of hidden Muon.
\textbf{(3)~$\alpha$ dose-response:} Sweeping $\alpha\in\{0, 0.5, 0.75, 0.9, 1.0\}$ raises $\mathrm{SR}$ monotonically ($5.25\to 31.01$) and lowers $\rho_{\mathrm{FR}}$ ($123.9\to 23.7$) and $|h|$ ($264.8\to 72.1$, $-72.8\%$), with $\alpha\in\{0.75,0.90\}$ leading LAMBADA ($602.1$) and WT-103 ($43.13$).
\textbf{(4)~$3$-seed checks ($\{42,123,777\}$):} $\mathrm{SR}$ ($30.00\pm 1.42$ vs.\ $5.19\pm 0.06$), $\rho_{\mathrm{FR}}$ ($23.5\pm 0.4$ vs.\ $123.7\pm 0.3$, $-81.0\%$), $|h|$ ($69.8\pm 2.1$ vs.\ $260.2\pm 20.9$, $-73.2\%$), WinoGrande ($52.91\pm 1.11\%$ vs.\ $51.49\pm 0.64\%$, $3/3$ seeds), and W8A8 ($+7.85\%$ vs.\ $+9.71\%$) replicate alongside a consistent $+0.39$ FW PPL trade-off.

\section{Phase Transitions, Causality, and Universality}
\label{sec:causal_tot}

\subsection{Synthetic Zipf Phase Boundary}
\label{sec:zipf_phase}

\begin{table*}[t]
\centering
\caption{Cross-mechanism universality and falsification controls at $79.42\mathrm{M}$ ($\eta_{\text{emb}}=4.8\times 10^{-3}$, $3{,}000$ steps, $16$-sequence/$16{,}384$-token probe; tied models share \texttt{tok\_emb} and \texttt{lm\_head}, marked ``---'' in \texttt{lm\_head} SR). \textbf{Panel A:} Orthogonalizing only the output \texttt{lm\_head} reproduces the Fisher-Rao conditioning ($\rho_{\mathrm{FR}}=21.6$), crest reduction ($0.622$), outlier suppression ($77.3$), and static $\mathrm{W8A8}$ gain ($+3.79\%$), whereas \texttt{tok\_emb}-only orthogonalization leaves $\rho_{\mathrm{FR}}=125.3$ and Peak $|h|=145.1$. \textbf{Panel B:} Removing QK-Norm preserves EmbOrth's geometric and outlier gains ($\rho_{\mathrm{FR}}: 123.0\to 22.6$, Peak $|h|: 235.9\to 78.3$). \textbf{Panel C:} Adding an explicit \texttt{lm\_head.bias} absorbs token-frequency unigram bias ($r(b,\log f)=0.864$ vs.\ $0.641$) yet falsifies a pure $1\mathrm{D}$-unigram explanation: EmbOrth still raises $\mathrm{SR}$ to $32.1$, cuts $\rho_{\mathrm{FR}}$ to $21.4$ and Peak $|h|$ to $75.9$, and yields FW-16k PPL $25.21$ ($+0.39$ vs.\ Muon + bias). Bold = best, underline = second best per panel on ranked geometry/PPL columns (underline omitted when $<3$ entries).}
\label{tab:tot_universality}
\small
\resizebox{\textwidth}{!}{%
\begin{tabular}{@{}lcccccccccc@{}}
\toprule
Configuration & \makecell[c]{\texttt{tok\_emb}\\SR} & \makecell[c]{\texttt{lm\_head}\\SR} & \makecell[c]{$\rho_{\mathrm{FR}}$\\($\lambda_1/\lambda_{\text{med}}$)} & \makecell[c]{Pre-Norm\\Crest} & \makecell[c]{Global\\Peak $|h|$} & \makecell[c]{Pos-0\\Sink} & \makecell[c]{Static\\W8A8} & \makecell[c]{FW-16k\\PPL} & \makecell[c]{BoolQ\\Acc} & \makecell[c]{Bias corr.\\$r(b,\log f)$} \\
\midrule
\multicolumn{11}{@{}l@{}}{\textbf{Panel A. Untied Weight Dissection ($\eta_{\text{emb}}=4.8\times 10^{-3}$, \texttt{tok\_emb} $\neq$ \texttt{lm\_head})}} \\
Untied Muon (no orth) & 50.12 & 4.28 & 127.4 & 1.560 & 151.4 & 2.45\% & +9.15\% & \textbf{24.74} & 61.53\% & --- \\
Untied \texttt{lm\_head}-orth & \underline{52.71} & \textbf{25.92} & \textbf{21.6} & \textbf{0.622} & \textbf{77.3} & \textbf{1.32\%} & \textbf{+3.79\%} & \underline{25.23} & 57.95\% & --- \\
Untied \texttt{tok\_emb}-orth & \textbf{211.34} & \underline{4.35} & \underline{125.3} & \underline{1.446} & \underline{145.1} & \underline{1.61\%} & \underline{+6.77\%} & 25.46 & 60.64\% & --- \\
\cmidrule{1-11}
\multicolumn{11}{@{}l@{}}{\textbf{Panel B. QK-Norm Removal Control (Tied, No QK-Norm, $\eta_{\text{emb}}=4.8\times 10^{-3}$)}} \\
No-QK-Norm Muon & 5.06 & --- & 123.0 & 2.126 & 235.9 & 4.16\% & +14.89\% & \textbf{25.18} & 58.93\% & --- \\
No-QK-Norm EmbOrth & \textbf{30.20} & --- & \textbf{22.6} & \textbf{0.554} & \textbf{78.3} & \textbf{2.60\%} & \textbf{+10.93\%} & 25.60 & 58.07\% & --- \\
\cmidrule{1-11}
\multicolumn{11}{@{}l@{}}{\textbf{Panel C. Output Unigram-Bias Falsification (Tied + \texttt{lm\_head.bias}, $\eta_{\text{emb}}=4.8\times 10^{-3}$)}} \\
Muon + \texttt{lm\_head.bias} & 5.41 & --- & 115.7 & 2.397 & 256.0 & 2.46\% & \textbf{+6.34\%} & \textbf{24.82} & 61.44\% & 0.641 \\
EmbOrth + \texttt{lm\_head.bias} & \textbf{32.13} & --- & \textbf{21.4} & \textbf{0.608} & \textbf{75.9} & \textbf{1.90\%} & +7.72\% & 25.21 & 60.37\% & 0.864 \\
\bottomrule
\end{tabular}%
}
\end{table*}

To vary Zipf skew independently of natural text, we train $4$-layer decoders ($V=8{,}192$, $d=256$, $600$ steps) across unigram exponents $\gamma\in\{0.0, 0.5, 1.0, 1.3\}$ (head/tail ratio $1.0\to 6{,}138\times$, Figure~\ref{fig:tot_causal_phase}a). On uniform targets ($\gamma=0$), raw Muon dominates AdamW in CE ($6.817$ vs.\ $7.183$) with balanced row norms ($1.002\times$). As $\gamma$ rises, raw Muon's head/tail ratio swells ($1.72\times \to 2.52\times \to 2.86\times$) until AdamW overtakes it in validation CE at $\gamma=1.3$ ($5.782$ vs.\ $5.800$; raw Muon head CE $6.344$), while AdamW collapses $\mathrm{SR}$ ($121.8\to 7.46$) and spikes $\rho_{\mathrm{FR}}$ ($1.80\to 43.67$). Full EmbOrth keeps head/tail row norms flat ($1.13\times$) and cuts $\rho_{\mathrm{FR}}$ by \textbf{$-72.1\%$} ($12.19$ vs.\ $43.67$), pinning the AdamW-vs.-Muon phase crossover to Zipfian scale disparity.

\subsection{Bidirectional Causal Switching and Hysteresis}
\label{sec:causal_switch}

We isolate optimizer causation via bidirectional switching at step $1{,}500$ ($50\%$ budget) from identical $79\mathrm{M}$ checkpoints (\texttt{seed=123}, $4.8\times 10^{-3}$, Figure~\ref{fig:tot_causal_phase}b). At step $1{,}500$, the AdamW-emb origin sits collapsed ($\mathrm{SR}=6.05$, $\rho_{\mathrm{FR}}=104.6$, Crest $2.18$, Peak $|h|=280.4$), whereas EmbOrth stands conditioned ($\mathrm{SR}=39.23$, $\rho_{\mathrm{FR}}=18.36$, Crest $0.47$, Peak $|h|=76.5$, W8A8 $+2.07\%$). By step $3{,}000$:
\textbf{(1)~$1\to 0$ (off):} collapses $\mathrm{SR}$ ($39.2\to 13.1$), doubles $\rho_{\mathrm{FR}}$ ($18.4\to 40.1$), triples Crest ($0.47\to 1.28$), and doubles Peak $|h|$ ($76.5\to 155.9$, max $171.4$ vs.\ $67.6$ in $1\to 1$).
\textbf{(2)~$0\to 1$ (on):} lowers $\rho_{\mathrm{FR}}$ ($104.6\to 90.8$ vs.\ $123.9$ in $0\to 0$) and Peak $|h|$ ($280.4\to 230.3$) with slightly lower FW PPL ($24.64$ vs.\ $24.74$), yet exhibits strong \textbf{path hysteresis}: late orthogonalization cannot erase pre-built activation axes (Peak $230.3$ vs.\ $67.6$, W8A8 $+13.56\%$ vs.\ $+4.88\%$).

\subsection{Output-Space Universality and Bias Falsification}
\label{sec:universality}

Table~\ref{tab:tot_universality} dissects structural boundaries at $79.42\mathrm{M}$ ($4.8\times 10^{-3}$):
\textbf{(1)~Untied dissection (Panel~A):} Orthogonalizing \emph{only} output \texttt{lm\_head} reproduces nearly full pullback conditioning ($\rho_{\mathrm{FR}}=21.6$), Crest ($0.622$), Peak $|h|$ ($77.3$), Sink ($1.32\%$), and W8A8 gain ($+3.79\%$), whereas \texttt{tok\_emb}-only orthogonalization lifts \texttt{tok\_emb} $\mathrm{SR}=211.34$ yet leaves \texttt{lm\_head} collapsed ($4.35$), $\rho_{\mathrm{FR}}=125.3$, and Peak $|h|=145.1$---pinpointing conditioning to the \textbf{softmax output space}.
\textbf{(2)~QK-Norm removal (Panel~B):} Without QK-Norm, EmbOrth still slashes $\rho_{\mathrm{FR}}$ ($123.0\to 22.6$), Crest ($2.126\to 0.554$), Peak $|h|$ ($235.9\to 78.3$), and W8A8 error ($+14.89\%\to +10.93\%$).
\textbf{(3)~\texttt{+lm\_head.bias} falsification (Panel~C):} Adding explicit bias $b\in\mathbb{R}^V$ absorbs unigram priors ($r(b,\log f)=0.864$ vs.\ $0.641$ under Muon), yet EmbOrth \emph{still} lifts $\mathrm{SR}=32.13$, drops $\rho_{\mathrm{FR}}$ ($115.7\to 21.4$) and Peak $|h|$ ($256.0\to 75.9$), and keeps the $+0.39$ FW-16k PPL gap ($25.21$ vs.\ $24.82$, FW tail $5.726$ vs.\ $5.713$), falsifying a pure $1\mathrm{D}$-unigram explanation.

\section{Mechanisms: Pullback, Outliers, OOD, and BoolQ}
\label{sec:mechanisms}

\subsection{Spectral Conditioning, Outliers, and PTQ}
\label{sec:outliers_ptq}

\begin{figure*}[t]
  \centering
  \includegraphics[width=0.88\textwidth]{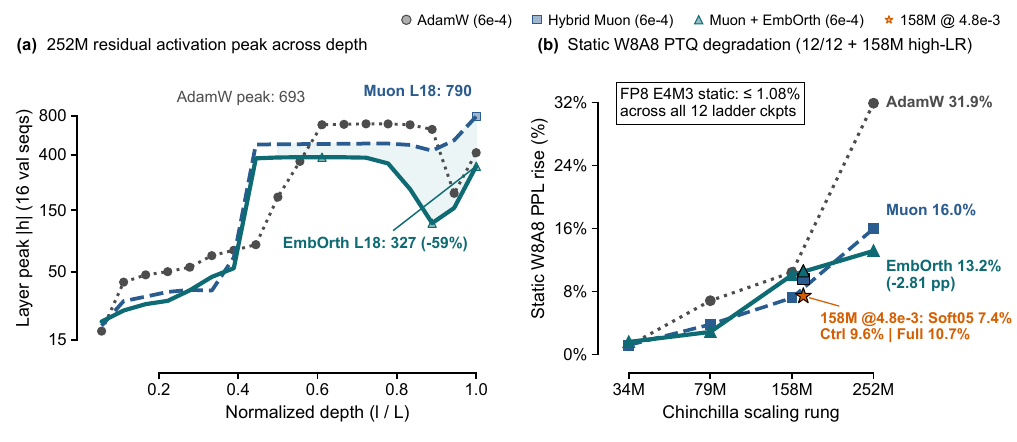}
  \caption{Layer-wise activation peaks and static PTQ sensitivity. \textbf{(a)} At $252\mathrm{M}$, AdamW peaks mid-network and Hybrid Muon climbs to $L_{18}$, whereas EmbOrth (Ours) decays cleanly. \textbf{(b)} Under static $\mathrm{W8A8}$, EmbOrth leads at $252\mathrm{M}$ and Soft-EmbOrth leads at $158\mathrm{M}$ (FP8 $\le 1.08\%$ across all $12$ models).}
  \label{fig:layer_quant}
\end{figure*}

Across all $12$ ladder models (Appendix Figure~\ref{fig:spectral}, Table~\ref{tab:app_fisher}), AdamW ($\mathrm{SR}=2.90$--$3.56$) and Hybrid Muon ($\mathrm{SR}=3.14$--$3.70$) collapse identically, while EmbOrth lifts $\mathrm{SR}$ $8.9\times$--$18.5\times$ ($32.03$--$57.97$) and cuts mean cosine $>10\times$ without hurting hidden $\mathrm{SR}$ ($129.66$ vs.\ $129.20$ at $252\mathrm{M}$, AdamW $67.38$). Under $\bar{G}_{\mathrm{FR}}$, Hybrid Muon's $\rho_{\mathrm{FR}}$ diverges with scale ($190.0\to 317.9$, AdamW $242.4$), whereas EmbOrth stays invariant at $52.1$--$54.4$ ($-82.9\%$ at $252\mathrm{M}$; $\lambda_1/\lambda_{p10}$ and $\lambda_1/\lambda_{p05}$ drop $653.7\to 107.2$ and $737.0\to 120.6$, full rank $d$). Via MSA's $d_{\mathrm{AI}}$, Hybrid Muon remains close to AdamW ($d_{\mathrm{AI}}=0.707$--$0.813$), whereas EmbOrth restructures pullback geometry ($1.097$--$1.372$). At $252\mathrm{M}$ (Figure~\ref{fig:layer_quant}), Hybrid Muon climbs monotonically to $790.02$ at $L_{18}$ ($|\cos v_1|=0.0019$), while EmbOrth peaks at $L_{11}$ ($383.4$, $-51.5\%$) and decays to $|x_{18}|=326.61$ ($-58.7\%$), cutting Pos-$0$ sinks \citep{xiao2024streamingllm} $-29.0\%$ ($7.07\%\to 5.02\%$) and static $\mathrm{W8A8}$ error from $+31.92\%$ (AdamW) and $+15.98\%$ (Muon) to \textbf{$+13.17\%$} ($-2.81$\,pp; static $\mathrm{FP8~E4M3}\le 1.08\%$).

\subsection{Zipfian Crossover and BoolQ Prior-Bias Resolution}
\label{sec:zipf_boolq}

Stratifying $65{,}536$ tokens across training frequencies (Figure~\ref{fig:zipf}, Table~\ref{tab:app_zipf}, Appendix~\ref{app:zipf}) explains the OOD crossover: EmbOrth improves lower-frequency tokens on FineWeb-Edu at R1 ($-56,-67$\,m-nats) and R4 ($-24,-22$\,m-nats), whereas on WikiText-103 it trades a $20\mathrm{k}{+}$ tail cost ($+48.6$ to $+209.8$\,m-nats) for $101$--$20\mathrm{k}$ gains until $252\mathrm{M}$ flips net OOD CE negative ($-2.1$\,m-nats, $25.69$ vs.\ $25.72$). On LAMBADA ($17.8\%$ tail tokens vs.\ $4.0\%$ in pretraining), $79\mathrm{M}$ and $158\mathrm{M}$ deficits concentrate in $20\mathrm{k}{+}$, whereas $252\mathrm{M}$ regresses in both mid and tail buckets.

On BoolQ ($3{,}270$ examples, $62.17\%$ true Yes), EmbOrth's lower raw \texttt{acc\textsubscript{norm}} ($56.76\%$ vs.\ $61.19\%$ at $252\mathrm{M}$) reflects prior-margin calibration (Table~\ref{tab:app_boolq}): AdamW, Muon, and AF-Muon V2 emit positive Yes-vs.-No margins ($+0.80$ to $+1.79$), predicting ``Yes'' \textbf{$81.2\%$--$97.7\%$} of the time near the majority baseline (\texttt{balanced\_acc} $49.6\%$--$51.5\%$). Removing cone prior bias balances EmbOrth predictions ($71.7\%$ Yes at $252\mathrm{M}$; $50.15\%$ at $158\mathrm{M}$ Soft), achieving top balanced ($53.34\%$ Soft; $51.57\%$ vs.\ $50.37\%$ at $252\mathrm{M}$) and prior-calibrated accuracy ($55.96\%$).

\subsection{Surgical Scope and Cooldown Bounds}
\label{sec:ablations}

Table~\ref{tab:ablations} and Figure~\ref{fig:ablations} (Appendix~\ref{app:zipf}) establish structural boundaries: applying hidden Muon solely to residual-write matrices $\{W_V,W_O,W_{\text{down}}\}$ ($36.8\%$) recovers $91.4\%$ of full-Muon gain ($4.1906\to 3.9207$ vs.\ $3.8952$, extending \citealt{twelftree2026where}), $G_1$ gates \citep{qiu2025gated} reduce sinks $-21.2\%$, and late cooldown ($4\mathrm{k}\to 6\mathrm{k}$) underperforms unrelaxed Muon ($3.0798/3.0721$ vs.\ $3.0598$). At $34\mathrm{M}$, untying prevents collapse ($\mathrm{SR}=156.90$), raw Muon crashes WT-103 tails ($+707$\,m-nats), dropping Step~C collapses loss ($61.40$ FW), and \texttt{seed=123} replicates gains across FW, WT-103, LAMBADA, and ARC-E.

\section{Related Work}
\label{sec:related}

Muon \citep{jordan2024muon} and Moonlight \citep{liu2025moonlight} introduced $\mathrm{NS}_5$ updates on hidden layers, localized to value/output circuits by \citet{twelftree2026where}. AdaMuon \citep{adamuon2025} and NorMuon \citep{normuon2025} modify hidden scaling, while AF-Muon \citep{afmuon2026} addresses tied embeddings without AdamW states. EmbOrth shows retaining coordinate adaptivity upstream of transposed orthogonalization solves heavy-tailed skew with $0.0$\,MB extra state, linking embedding anisotropy \citep{gao2019degeneration,ethayarajh2019contextual}, massive activations \citep{sun2024massive}, sinks \citep{xiao2024streamingllm}, QK-Norm \citep{dehghani2023vit22b}, $G_1$ gates \citep{qiu2025gated}, and MSA pullbacks \citep{caycogajic2026msa}.

\section{Conclusion and Discussion}
\label{sec:conclusion}

Our results support an enduring principle for heavy-tailed output spaces: \textbf{local adaptivity and global spectral conditioning are orthogonal preconditioning axes}. Coordinate normalization equalizes row norms across Zipfian skew yet leaves a rank-$1$ $\mathrm{sign}(\bar{h})$ mode; transposed polar orthogonalization eliminates directional collapse while preserving scale balance, acting specifically on output heads rather than input lookups. Under $\alpha\approx 0.5$--$0.9$ (PPL) or $\alpha=1.0$ (outlier/PTQ control at $\eta_{\text{emb}}\approx 4$--$8\times\eta_{\text{Muon}}$), honest boundaries remain: scale stops at $252\mathrm{M}$ ($1\mathrm{B}+$ untested), switching exhibits hysteresis, high-LR $\alpha=1.0$ keeps a $+0.39$ FW PPL trade-off even with unigram bias, and $252\mathrm{M}$ LAMBADA tail losses stay open.

\section*{AI Use Statement}
Automated coding, orchestration, and formatting assistants helped scaffold training harnesses, generate figure and table scripts directly from logged JSON diagnostics, and audit \LaTeX\ compliance. All proofs, mechanisms, diagnostic metrics, and reported numbers were verified by the authors.

\section*{Impact Statement}
This work advances pretraining optimization understanding and 8-bit post-training quantization robustness in compact language models without introducing new societal risks beyond standard open-web pretraining.

\clearpage
\section*{Acknowledgements}
We thank the open-source PyTorch and FineWeb-Edu communities for the tooling and datasets supporting this study.

\bibliography{refs}
\bibliographystyle{icml2027}

\newpage
\appendix
\onecolumn

\section{Theoretical Proofs: Theorem~\ref{thm:rank1_skew} and Proposition~\ref{prop:bulk_crest}}
\label{app:proofs}

\begin{proof}[Proof of Theorem~\ref{thm:rank1_skew}]
\textbf{(1)~Shared rank-$1$ negative gradient.} For any row $v\in\mathcal{R}$ never appearing as a positive target in batch $t=1,\dots,B$, the cross-entropy gradient row is $g_v = \frac{1}{B}\sum_{t=1}^B p_{t,v} h_t = \bar{p}_v \bar{h} + \frac{1}{B}\sum_{t=1}^B p_{t,v}(h_t - \bar{h})$. Since $p_{t,v}\ge 0$, triangle inequality gives
\[
  \|g_v - \bar{p}_v \bar{h}\|_2 \le \frac{1}{B}\sum_{t=1}^B p_{t,v}\|\delta h_t\|_2 \le \bar{p}_v \max_{t}\|\delta h_t\|_2.
\]
Concatenating all rows $v\in\mathcal{R}$ gives $G_{\mathcal{R}} = \bar{p}_{\mathcal{R}}\bar{h}^\top + E_{\mathcal{R}}$ where $\|E_{\mathcal{R}}\|_2 \le \|E_{\mathcal{R}}\|_F \le \|\bar{p}_{\mathcal{R}}\|_2 \max_t \|\delta h_t\|_2$. By Weyl's singular value inequality, $\sigma_1(G_{\mathcal{R}}) \ge \sigma_1(\bar{p}_{\mathcal{R}}\bar{h}^\top) - \|E_{\mathcal{R}}\|_2 = \|\bar{p}_{\mathcal{R}}\|_2 \|\bar{h}\|_2 - \|E_{\mathcal{R}}\|_2$. When $\|\bar{h}\|_2 \gg \max_t\|\delta h_t\|_2$ (heavy mean shift in residual stream), $G_{\mathcal{R}}$ concentrates near the rank-$1$ outer product $\bar{p}_{\mathcal{R}}\bar{h}^\top$.

\textbf{(2)~AdamW sign projection.} Under local stationarity of negative-only updates across EMA windows ($\tau_1,\tau_2 > 0$), $m_{t,v} \approx (1-\beta_1)\tau_1 \bar{p}_v \bar{h}$ and $\hat{v}_{t,v} \approx (1-\beta_2)\tau_2^2 \bar{p}_v^2 (\bar{h}^{\odot 2})$. Thus, for coordinates where $\bar{p}_v |\bar{h}_j| \gg \epsilon$,
\[
  [\Delta_{\mathrm{Adam}}]_{v,j} = \frac{\hat{m}_{t,v,j}}{\sqrt{\hat{v}_{t,v,j}}+\epsilon} \propto \frac{\bar{p}_v \bar{h}_j}{|\bar{p}_v \bar{h}_j|} = \mathrm{sign}(\bar{h}_j).
\]
Consequently, frequency factors $\bar{p}_v$ cancel out across rows (equalizing row norms from rare tail to mid buckets), while every row in $\mathcal{R}$ shifts in parallel toward the binary rank-$1$ matrix $\mathbf{1}_{|\mathcal{R}|}\,\mathrm{sign}(\bar{h})^\top$.

\textbf{(3)~Transposed polar orthogonalization.} Let $\Delta_{\mathrm{Adam}} = U \Sigma V^\top$ ($U\in\mathbb{R}^{V\times d}$, $V\in\mathbb{R}^{d\times d}$, $\Sigma=\mathrm{diag}(\sigma_1,\dots,\sigma_d)$) be the thin SVD of $\Delta_{\mathrm{Adam}}$. Transposing gives $\Delta_{\mathrm{Adam}}^\top = V \Sigma U^\top$, so odd polynomial iterations~\eqref{eq:ns5} commute with $V,U^\top$: $\mathrm{NS}_K(\Delta_{\mathrm{Adam}}^\top) = V\,p^{\circ K}(\Sigma/\|\Delta_{\mathrm{Adam}}\|_F)\,U^\top$. Transposing back preserves singular vectors $(U,V)$ and maps every non-zero singular value toward $1$, with exact polar limit $U_\star = U V^\top = \Delta_{\mathrm{Adam}}(\Delta_{\mathrm{Adam}}^\top \Delta_{\mathrm{Adam}})^{-1/2}$ obeying $U_\star^\top U_\star = I_d$. Thus any single rank-$1$ vector (whether $\bar{h}$ or $\mathrm{sign}(\bar{h})$) carries at most $1/d$ of unit spectral energy, eliminating directional collapse while preserving upstream coordinate adaptivity.
\end{proof}

\begin{proof}[Proof Outline for Proposition~\ref{prop:bulk_crest}]
For any normalized residual vector $h_t$, the trace of $G_{\mathrm{FR}}(h_t)$ equals the expected squared deviation $\mathrm{tr}(G_{\mathrm{FR}}(h_t)) = \mathbb{E}_{v\sim p_t}[\|w_v - \mu_t\|_2^2]$ of output embeddings under $p_t$. Averaging over tokens gives $\mathbb{E}_{t}[\mathrm{Var}_{p_t}(W_{\text{emb}} u)] = u^\top \bar{G}_{\mathrm{FR}} u \le \lambda_1(\bar{G}_{\mathrm{FR}})\|u\|_2^2$, showing that logit variance along any residual direction $u$ is bounded specifically by the top pullback eigenvalue $\lambda_1(\bar{G}_{\mathrm{FR}})$ rather than bulk Stable Rank $\mathrm{SR}=\|W_{\text{emb}}\|_F^2/\sigma_1^2$. Since RMSNorm rescales $x_t$ to norm $\sqrt{d}$ up to $\gamma_{\text{norm}}$, maximizing logit sensitivity under gradient updates requires concentrating residual energy $\kappa_{\text{crest}} = \max|x| / \mathrm{mean}\|x\|_2$ along coordinates coupling into high-curvature directions of $\bar{G}_{\mathrm{FR}}$ when $\max|h|\ge 20$. By contrast, in low-magnitude bulk regimes ($\max|h|<20$), small norm growth in $\|W_{\text{emb}}\|_F$ decouples extrinsic $\mathrm{SR}$ from $\lambda_1(\bar{G}_{\mathrm{FR}})$, generating the $34\mathrm{M}/79\mathrm{M}$ standard-LR counterexamples.
\end{proof}

\section{Forensic Gradient Audit and BoolQ Calibration Suite}
\label{app:forensics}

Table~\ref{tab:app_thm1_grad} reports the direct empirical verification of Theorem~\ref{thm:rank1_skew} at $79.42\mathrm{M}$ (step $1{,}500$, $20$-step gradient window, $V=50{,}257$, $n=28{,}036$ rare negative-only rows), showing both the $105\times$ raw gradient disparity ($0.0042$ vs.\ $0.00004$ mean row norm in top-$100$ vs.\ $20\mathrm{k}{+}$) and how EmbOrth restores full-matrix $\mathrm{SR}=338.40$ ($211.08$ rare negative-only) while on the Hybrid Muon (AdamW-emb) trajectory reducing $\mathrm{sign}(\bar{h})$ cosine from $0.2088$ down to $0.0412$ ($0.25\%$ energy on $\bar{h}$; on the EmbOrth-conditioned step-$1{,}500$ checkpoint, a counterfactual AdamW step locks onto $\mathrm{sign}(\bar{h})$ at $|\cos|=0.7337$, $\mathrm{SR}=1.45$, whereas EmbOrth holds $|\cos|=0.0704$, $\mathrm{SR}=300.71$). Table~\ref{tab:app_boolq} details the full $20$-checkpoint BoolQ margin and prior-calibration audit across $3{,}270$ validation items.

\begin{table}[!htbp]
\centering
\caption{Theorem~2.1 forensic gradient and update audit on the $79.42\mathrm{M}$ Hybrid Muon (AdamW-emb) trajectory ($\eta_{\text{emb}}=4.8\times 10^{-3}$, seed $123$) at step $1{,}500$ ($20$ steps, $81{,}920$ tokens, $V=50{,}257$). While the raw mean gradient $\bar{g}$ concentrates energy in a rank-$1$ subspace aligned with the hidden-state mean $\bar{h}$, AdamW's coordinate normalization inflates rare negative-only rows ($n=28{,}036$) and induces $\mathrm{sign}(\bar{h})$ alignment ($|\cos|=0.2088$, $\mathrm{SR}=6.68$). EmbOrth suppresses both $\bar{h}$ and $\mathrm{sign}(\bar{h})$ alignment while restoring high update Stable Rank ($338.40$ full, $211.08$ rare negative-only).}
\label{tab:app_thm1_grad}
\small
\begin{tabular}{@{}lccc@{}}
\toprule
Metric / Subspace & \makecell[c]{Raw Grad\\($g_{\text{mean}}$)} & \makecell[c]{AdamW\\($\Delta_{\mathrm{Adam}}$)} & \makecell[c]{EmbOrth\\($\Delta_{\mathrm{EmbOrth}}$)} \\
\midrule
\multicolumn{4}{@{}l@{}}{\textbf{Full Embedding Matrix ($V=50{,}257$ rows)}} \\
Stable Rank ($\mathrm{SR}$) & 2.47 & 8.11 & \textbf{338.40} \\
Top-1 Singular Energy & 40.42\% & 12.33\% & \textbf{0.30\%} \\
\cmidrule{1-4}
\multicolumn{4}{@{}l@{}}{\textbf{Rare Neg-Only Rows ($n=28{,}036$)}} \\
Stable Rank ($\mathrm{SR}$) & 2.13 & 6.68 & \textbf{211.08} \\
Top-1 Singular Energy & 46.95\% & 14.98\% & \textbf{0.47\%} \\
Mean $|\cos(\cdot,\bar{h})|$ & 0.6192 & 0.1563 & \textbf{0.0688} \\
Mean $|\cos(\cdot,\mathrm{sign}(\bar{h}))|$ & 0.1336 & 0.2088 & \textbf{0.0412} \\
Energy on $\bar{h}$ & 44.25\% & 2.23\% & \textbf{0.25\%} \\
\cmidrule{1-4}
\multicolumn{4}{@{}l@{}}{\textbf{Per-Bucket Frobenius Energy Share}} \\
Top 1--100 & 36.95\% & 0.12\% & 0.24\% \\
101--1k & 20.90\% & 1.06\% & 2.11\% \\
1k--5k & 20.89\% & 5.87\% & 9.87\% \\
5k--20k & 17.12\% & 30.57\% & 34.46\% \\
20k+ (Tail) & 4.14\% & 62.38\% & 53.32\% \\
\bottomrule
\end{tabular}
\end{table}

\begin{table*}[!htbp]
\centering
\caption{Complete $20$-checkpoint BoolQ prior-bias audit ($3{,}270$ validation examples, ground-truth Yes rate $62.17\%$). Raw \texttt{acc\textsubscript{norm}} tracks majority-class Yes prediction rate driven by the mean logit margin $\log p(\text{yes}) - \log p(\text{no})$: models with positive margin predict Yes $81$--$98\%$ of the time and sit near the $62.17\%$ majority baseline, whereas Balanced Acc, AUC-ROC, and Prior-Calibrated Acc stay tightly clustered ($49.6$--$56.0\%$) across all optimizers and scales. Bold = best, underline = second best per group on Balanced Acc, AUC-ROC, and Prior-Cal Acc.}
\label{tab:app_boolq}
\scriptsize
\renewcommand{\arraystretch}{0.95}
\resizebox{\textwidth}{!}{%
\begin{tabular}{@{}llcccccc@{}}
\toprule
Group & Configuration & \makecell[c]{Acc\\(\%)} & \makecell[c]{Yes-Rate\\(\%)} & \makecell[c]{Balanced\\Acc (\%)} & \makecell[c]{AUC-ROC\\(\%)} & \makecell[c]{Prior-Cal\\Acc (\%)} & \makecell[c]{Mean\\Margin} \\
\midrule
 & AdamW & 60.67\% & 95.44\% & 49.59\% & 50.71\% & 53.27\% & $+1.5211$ \\
 & Hybrid Muon & 61.19\% & 94.56\% & \underline{50.37\%} & \textbf{54.43\%} & \underline{55.87\%} & $+1.4623$ \\
\multirow{-3}{*}{252M ($6\times 10^{-4}$)} & Muon + EmbOrth & 56.76\% & 71.71\% & \textbf{51.57\%} & \underline{53.88\%} & \textbf{55.96\%} & $+0.4640$ \\
\cmidrule{1-8}
 & AdamW & 57.98\% & 78.69\% & \underline{51.06\%} & \textbf{53.44\%} & \textbf{55.32\%} & $+0.7148$ \\
 & Hybrid Muon & 61.07\% & 95.90\% & 49.89\% & 51.41\% & 54.34\% & $+1.3155$ \\
\multirow{-3}{*}{158M ($6\times 10^{-4}$)} & Muon + EmbOrth & 55.87\% & 67.77\% & \textbf{51.64\%} & \underline{52.33\%} & \underline{54.98\%} & $+0.4179$ \\
\cmidrule{1-8}
 & AdamW-emb ($4.8\times 10^{-3}$, $\alpha=0$) & 60.34\% & 90.15\% & 50.60\% & \underline{53.32\%} & \underline{54.98\%} & $+1.0996$ \\
 & Soft-EmbOrth ($4.8\times 10^{-3}$, $\alpha=0.5$) & 53.18\% & 50.15\% & \textbf{53.34\%} & \textbf{54.19\%} & \textbf{55.90\%} & $-0.0233$ \\
\multirow{-3}{*}{158M High-LR} & Full EmbOrth ($4.8\times 10^{-3}$, $\alpha=1.0$) & 49.51\% & 44.83\% & \underline{50.82\%} & 51.60\% & 53.15\% & $-0.1302$ \\
\cmidrule{1-8}
 & AdamW + AdamW & 61.68\% & 97.37\% & 50.16\% & \textbf{52.26\%} & \underline{54.46\%} & $+1.6238$ \\
 & AdamW + EmbOrth ($2\times 2$) & 49.60\% & 47.13\% & 50.32\% & 50.08\% & 52.66\% & $-0.0845$ \\
 & Hybrid Muon & 58.99\% & 81.16\% & \textbf{51.49\%} & \underline{51.99\%} & 54.43\% & $+0.8040$ \\
\multirow{-4}{*}{79M ($6\times 10^{-4}$)} & Muon + EmbOrth & 48.38\% & 41.19\% & \underline{50.56\%} & 50.80\% & \textbf{54.50\%} & $-0.2253$ \\
\cmidrule{1-8}
 & AF-Muon V2 (def $1.04\times 10^{-3}$) & 60.98\% & 95.57\% & 49.88\% & 49.86\% & 53.43\% & $+1.4696$ \\
 & AF-Muon V2 (hi $3.125\times 10^{-3}$) & 59.72\% & 89.11\% & \underline{50.22\%} & 52.65\% & 54.68\% & $+1.1404$ \\
 & Hybrid Muon ($4.8\times 10^{-3}$, $\alpha=0$) & 60.95\% & 94.62\% & 50.09\% & 50.88\% & 53.76\% & $+1.2019$ \\
 & Soft-EmbOrth ($\alpha=0.5$) & 61.38\% & 91.38\% & \textbf{51.39\%} & \textbf{54.58\%} & \textbf{55.44\%} & $+1.3742$ \\
 & EmbOrth ($\alpha=0.75$) & 61.53\% & 97.16\% & 50.05\% & 49.76\% & 52.54\% & $+1.7854$ \\
 & EmbOrth ($\alpha=0.90$) & 61.65\% & 97.65\% & 50.06\% & \underline{52.81\%} & \underline{55.17\%} & $+1.7690$ \\
\multirow{-7}{*}{79M High-LR / AF} & Full EmbOrth ($\alpha=1.0$) & 58.78\% & 85.29\% & 50.20\% & 52.09\% & 54.59\% & $+0.8782$ \\
\bottomrule
\end{tabular}%
}
\end{table*}

\section{Scaling Architecture Specifications, Algorithm, and Diagnostic Protocols}
\label{app:arch}

Table~\ref{tab:app_arch} details widths, depths, parameter counts, embedding shares, token budgets, and exact model FLOPs across all four Chinchilla-optimal ladder rungs, and \Cref{alg:emborth} lists the full EmbOrth update step. All checkpoints use GPT-2 BPE tokenization ($V = 50{,}257$, padded to $50{,}304$, context length $1{,}024$). Embedding SVD computes exact thin singular values of $W_{\text{emb}}$ in float64 on CPU and estimates mean pairwise cosine similarity over $2{,}000$ uniformly sampled rows (\texttt{seed=42}). Hidden Stable Rank $\|W\|_F^2 / \|W\|_2^2$ averages over all $7L$ hidden 2D matrices (\texttt{wq, wk, wv, wo, w\_gate, w\_up, w\_down}). Attention sinks average position-$0$ attention weight across $i \ge 1$, all layers, and all heads over $16$ held-out FineWeb-Edu sequences ($16{,}384$ tokens); \textbf{Global Peak $|h|$} (Tables~\ref{tab:scaling}--\ref{tab:highlr}) records maximum absolute post-block residual activation across layers $1\dots L$, whereas \textbf{Final-Layer Peak $|x_L|$} (Table~\ref{tab:app_fisher}) measures max $|x|$ entering final RMSNorm (layer $L$). Static PTQ calibrates per-tensor scales on $4$ held-out sequences and evaluates on $16$ unseen sequences across all $7L$ linear projections.

\begin{table*}[!htbp]
\centering
\caption{Exact architectural and Chinchilla-optimal compute specifications across all four scaling ladder rungs.}
\label{tab:app_arch}
\small
\resizebox{\textwidth}{!}{%
\begin{tabular}{@{}llccccccccccc@{}}
\toprule
Rung & Model & $d_{\text{model}}$ & $L$ & $H / H_{kv}$ & $d_{\text{ff}}$ & Total $N$ & Non-Emb $N$ & Emb Share & Steps & Tokens $D$ & $D/N$ & Exact FLOPs \\
\midrule
R1 & MiniLLaMA-34M & 384 & 8 & 6/2 & 1280 & 34.27M & 14.95M & 56.4\% & 1,300 & 0.682B & 19.89$\times$ & $1.66e+17$ \\
R2 & MiniLLaMA-79M & 576 & 12 & 9/3 & 1920 & 79.42M & 50.45M & 36.5\% & 3,000 & 1.573B & 19.80$\times$ & $8.83e+17$ \\
R3 & MiniLLaMA-158M & 768 & 16 & 12/4 & 2560 & 158.20M & 119.57M & 24.4\% & 6,000 & 3.146B & 19.88$\times$ & $3.46e+18$ \\
R4 & MiniLLaMA-252M & 960 & 18 & 15/5 & 3072 & 251.82M & 203.53M & 19.2\% & 9,600 & 5.033B & 19.99$\times$ & $8.67e+18$ \\
\bottomrule
\end{tabular}%
}
\end{table*}

\begin{algorithm}[!htbp]
  \caption{EmbOrth Update Step for $W_{\text{emb}} \in \mathbb{R}^{V \times d}$ ($V > d$)}
  \label{alg:emborth}
  \begin{algorithmic}[1]
    \REQUIRE Gradient $g_t$, states $(m_{t-1}, v_{t-1})$, step $t$, $\eta_{\text{emb}}$, $\lambda$, $(\beta_1,\beta_2,\epsilon)$, $\alpha \in [0,1]$, $K=5$
    \STATE $m_t \leftarrow \beta_1 m_{t-1} + (1 - \beta_1) g_t$; \ $v_t \leftarrow \beta_2 v_{t-1} + (1 - \beta_2) g_t^2$
    \STATE $\hat{m}_t \leftarrow m_t / (1 - \beta_1^t)$; \ $\hat{v}_t \leftarrow v_t / (1 - \beta_2^t)$; \ $\Delta_{\text{Adam}} \leftarrow \hat{m}_t / (\sqrt{\hat{v}_t} + \epsilon)$
    \STATE $\rho_{\text{in}} \leftarrow \mathrm{RMS}(\Delta_{\text{Adam}})$
    \IF{$\alpha > 0$}
      \STATE $U_{\text{orth}} \leftarrow \mathrm{NS}_K(\Delta_{\text{Adam}}^\top)^\top$ \COMMENT{$d \times d$ Gram, $\mathcal{O}(K V d^2)$}
      \STATE $\widehat{U} \leftarrow U_{\text{orth}} \cdot (\rho_{\text{in}} / \max(\mathrm{RMS}(U_{\text{orth}}), 10^{-8}))$
      \STATE $\widetilde{U} \leftarrow \alpha \widehat{U} + (1 - \alpha)\Delta_{\text{Adam}}$
      \STATE $\Delta_{\text{final}} \leftarrow \widetilde{U} \cdot (\rho_{\text{in}} / \max(\mathrm{RMS}(\widetilde{U}), 10^{-8}))$
    \ELSE
      \STATE $\Delta_{\text{final}} \leftarrow \Delta_{\text{Adam}}$
    \ENDIF
    \STATE $W_{\text{emb}} \leftarrow (1 - \eta_{\text{emb}} \lambda) W_{\text{emb}} - \eta_{\text{emb}} \Delta_{\text{final}}$
  \end{algorithmic}
\end{algorithm}

\section{Measured Wall-Clock Throughput, Microbenchmarks, and Optimizer Memory}
\label{app:overhead}

Table~\ref{tab:overhead} compiles full $524{,}288$-token steady-state training throughput (excluding the first $10\%$ warmup steps) in Panel~A alongside $100$-iteration CUDA-event microbenchmarking (\texttt{micro\_bs=8}, \texttt{warmup=25}, explicit \texttt{torch.cuda.synchronize()}, float32 master weights with \texttt{bfloat16} autocast) on $1\times\mathrm{A100}$ and $1\times\mathrm{A6000}$ across AdamW, Hybrid Muon, Muon + EmbOrth, and AF-Muon V2 in Panel~B. Because EmbOrth reuses AdamW's $(m_t, v_t)$ buffers, it adds $0.0$\,MB persistent state and $0.0$\,MB peak VRAM over Hybrid Muon, adding $+4.2$--$+13.3$\,ms to \texttt{opt\_emb} on A100 ($9.4\times$ faster than AF-Muon V2 at $79\mathrm{M}$), amortizing over gradient accumulation to $<0.5\%$ in full steps.

\begin{table*}[!htbp]
\centering
\caption{\textbf{Panel A:} Measured steady-state training throughput (excluding initial $10\%$ warmup), step latency, persistent float32 optimizer-state memory, and theoretical $\mathrm{NS}_5$ FLOPs fraction ($524{,}288$ tok/step). ``---'' denotes runs executed on a different GPU tier; $^\dagger$R4 EmbOrth reports its initial $2\times\mathrm{A6000}$ segment (steps $20$--$5{,}560$) for iso-hardware pairing (its final $2\times\mathrm{A100}$ segment ran at $175{,}449$\,tok/s, $48.45\%$ MFU). \textbf{Panel B:} Decomposed CUDA-event microbenchmarking ($\mathrm{warmup}=25$, $\mathrm{iters}=100$, explicit \texttt{torch.cuda.synchronize()}, $\mathrm{micro\_bs}=8$, float32 master + \texttt{bfloat16} autocast) on $1\times\mathrm{A100}$ and $1\times\mathrm{A6000}$ including AF-Muon V2. EmbOrth adds $+4.2$--$+13.3$\,ms single-step kernel latency on A100 ($0.0$\,MB extra persistent state), which amortizes across gradient accumulation ($8$--$16\times$) to $<0.5\%$ of full $524{,}288$-token training step time.}
\label{tab:overhead}
\small
\resizebox{\textwidth}{!}{%
\begin{tabular}{@{}llccccccc@{}}
\toprule
\multicolumn{9}{@{}l@{}}{\textbf{Panel A. Full $524{,}288$-Token Steady-State Training Throughput and Optimizer Memory}} \\
\midrule
Scale & Method & Hardware & \makecell[c]{Throughput\\(tok/s)} & \makecell[c]{Step Time\\(ms)} & \makecell[c]{$\Delta$ Time vs.\\Muon} & \makecell[c]{MFU\\(\%)} & \makecell[c]{Opt.\ State\\(MB)} & \makecell[c]{Emb $\mathrm{NS}_5$\\FLOPs} \\
\midrule
 & AdamW & $1\times\mathrm{A6000}$ & 244,060 & 2,148.2 & $-1.57\%$ & 38.32 & 261.4 & 0\% \\
 & Hybrid Muon & $1\times\mathrm{A6000}$ & 240,237 & 2,182.4 & ref & 37.72 & 204.4 & 0\% \\
\multirow{-3}{*}{R1: 34.27M} & Muon + EmbOrth & $1\times\mathrm{A6000}$ & 241,076 & 2,174.8 & $-0.35\%$ & 37.85 & 204.4 & 0.117\% \\
\cmidrule{1-9}
 & AdamW & $1\times\mathrm{A6000}$ & 111,604 & 4,697.7 & $+0.12\%$ & 40.43 & 605.9 & 0\% \\
 & Hybrid Muon & $1\times\mathrm{A6000}$ & 111,737 & 4,692.2 & ref & 40.47 & 413.6 & 0\% \\
\multirow{-3}{*}{R2: 79.42M} & Muon + EmbOrth & $1\times\mathrm{A100}$ & 241,507 & 2,170.9 & --- & 43.46 & 413.6 & 0.114\% \\
\cmidrule{1-9}
 & AdamW & $2\times\mathrm{A6000}$ & 133,216 & 3,935.6 & $-1.06\%$ & 47.28 & 1,207.0 & 0\% \\
 & Hybrid Muon & $2\times\mathrm{A6000}$ & 131,810 & 3,977.6 & ref & 46.78 & 751.0 & 0\% \\
\multirow{-3}{*}{R3: 158.20M} & Muon + EmbOrth & $2\times\mathrm{A6000}$ & 132,479 & 3,957.5 & $-0.51\%$ & 47.02 & 751.0 & 0.104\% \\
\cmidrule{1-9}
 & AdamW & $4\times\mathrm{A100}$ & 355,635 & 1,474.2 & --- & 49.11 & 1,921.2 & 0\% \\
 & Hybrid Muon & $2\times\mathrm{A6000}$ & 83,266 & 6,296.6 & ref & 46.29 & 1,145.0 & 0\% \\
\multirow{-3}{*}{R4: 251.82M} & Muon + EmbOrth & $2\times\mathrm{A6000}^\dagger$ & 82,749 & 6,335.9 & $+0.62\%$ & 46.00 & 1,145.0 & 0.104\% \\
\bottomrule
\end{tabular}%
}

\vspace{6pt}

\resizebox{\textwidth}{!}{%
\begin{tabular}{@{}llccccccc@{}}
\toprule
\multicolumn{9}{@{}l@{}}{\textbf{Panel B. Decomposed 100-Iteration CUDA-Event Microbenchmark (\texttt{micro\_bs}=8, \texttt{seq\_len}=1024, fp32 master + bf16 autocast)}} \\
\midrule
Scale (GPU) & Optimizer & \makecell[c]{Fwd\\(ms)} & \makecell[c]{Bwd\\(ms)} & \makecell[c]{Opt Hid\\(ms)} & \makecell[c]{Opt Emb\\(ms)} & \makecell[c]{Opt Tot\\mean$\pm$std (med)} & \makecell[c]{Full Step\\mean$\pm$std (med)} & \makecell[c]{Opt State\\(MB)} \\
\midrule
 & AdamW & 18.55 & 23.72 & 0.31 & 0.38 & 0.71$\pm$0.18 (0.67) & 42.99$\pm$4.35 (42.89) & 261.4 \\
 & Hybrid Muon & 17.79 & 26.04 & 39.17 & 3.17 & 37.82$\pm$6.20 (35.67) & 81.66$\pm$9.05 (79.29) & 204.4 \\
 & Muon + EmbOrth & 14.90 & 25.97 & 34.40 & 7.40 & 45.52$\pm$4.51 (45.74) & 86.41$\pm$6.36 (86.77) & 204.4 \\
\multirow{-4}{*}{R1 (34M) (A100)} & AF-Muon V2 & 18.03 & 26.43 & 39.48 & 119.04 & 151.63$\pm$15.70 (155.89) & 196.10$\pm$17.08 (199.59) & 130.7 \\
\cmidrule{1-9}
 & AdamW & 23.61 & 47.86 & 0.95 & 0.56 & 1.48$\pm$0.05 (1.47) & 72.96$\pm$0.72 (72.73) & 605.9 \\
 & Hybrid Muon & 25.94 & 47.84 & 54.20 & 4.21 & 50.55$\pm$8.20 (48.96) & 124.34$\pm$8.72 (122.59) & 413.6 \\
 & Muon + EmbOrth & 23.71 & 47.86 & 48.86 & 11.55 & 56.95$\pm$5.62 (55.88) & 128.52$\pm$5.85 (127.34) & 413.6 \\
\multirow{-4}{*}{R2 (79M) (A100)} & AF-Muon V2 & 25.86 & 47.85 & 53.25 & 108.08 & 163.63$\pm$14.42 (166.13) & 237.35$\pm$14.92 (240.07) & 303.0 \\
\cmidrule{1-9}
 & AdamW & 38.01 & 78.13 & 2.19 & 0.73 & 2.91$\pm$0.09 (2.89) & 119.05$\pm$0.32 (119.14) & 1207.0 \\
 & Hybrid Muon & 39.73 & 78.02 & 68.75 & 5.34 & 67.46$\pm$5.95 (67.66) & 185.21$\pm$6.20 (185.41) & 751.0 \\
 & Muon + EmbOrth & 38.02 & 78.11 & 56.41 & 15.23 & 76.37$\pm$8.21 (76.91) & 192.50$\pm$8.24 (193.12) & 751.0 \\
\multirow{-4}{*}{R3 (158M) (A100)} & AF-Muon V2 & 39.66 & 78.05 & 68.04 & 108.22 & 177.23$\pm$19.11 (182.26) & 294.95$\pm$19.23 (299.78) & 603.5 \\
\cmidrule{1-9}
 & AdamW & 54.02 & 111.93 & 3.70 & 0.91 & 4.61$\pm$0.05 (4.60) & 170.56$\pm$0.25 (170.60) & 1921.2 \\
 & Hybrid Muon & 55.01 & 111.93 & 74.60 & 4.97 & 81.33$\pm$9.15 (78.88) & 248.27$\pm$9.46 (245.91) & 1145.0 \\
 & Muon + EmbOrth & 54.07 & 111.90 & 72.73 & 18.25 & 91.71$\pm$8.34 (91.94) & 257.68$\pm$8.33 (257.97) & 1145.0 \\
\multirow{-4}{*}{R4 (252M) (A100)} & AF-Muon V2 & 55.34 & 111.86 & 81.54 & 113.47 & 185.16$\pm$13.93 (177.58) & 352.36$\pm$14.00 (344.88) & 960.6 \\
\cmidrule{1-9}
 & Hybrid Muon & 46.72 & 93.54 & 32.23 & 4.93 & 33.25$\pm$0.11 (33.25) & 173.52$\pm$0.28 (173.50) & 413.6 \\
 & Muon + EmbOrth & 46.92 & 93.65 & 27.92 & 15.11 & 43.45$\pm$1.11 (43.26) & 184.02$\pm$1.13 (183.88) & 413.6 \\
\multirow{-3}{*}{R2 (79M) (A6000)} & AF-Muon V2 & 46.89 & 93.67 & 35.44 & 72.89 & 102.65$\pm$0.24 (102.64) & 243.21$\pm$0.34 (243.20) & 303.0 \\
\cmidrule{1-9}
 & Hybrid Muon & 109.16 & 233.59 & 108.54 & 8.12 & 117.08$\pm$0.20 (117.15) & 459.84$\pm$0.30 (459.89) & 1145.0 \\
 & Muon + EmbOrth & 109.45 & 233.62 & 109.28 & 27.86 & 136.93$\pm$0.12 (136.97) & 480.01$\pm$0.23 (479.97) & 1145.0 \\
\multirow{-3}{*}{R4 (252M) (A6000)} & AF-Muon V2 & 109.32 & 234.03 & 109.34 & 124.41 & 234.05$\pm$0.64 (233.78) & 577.41$\pm$0.72 (577.33) & 960.6 \\
\bottomrule
\end{tabular}%
}
\end{table*}

\section{Complete Ablation Suite, Zipfian Tables, and Fisher-Rao Diagnostics}
\label{app:zipf}

\begin{figure*}[!htbp]
  \centering
  \includegraphics[width=\textwidth]{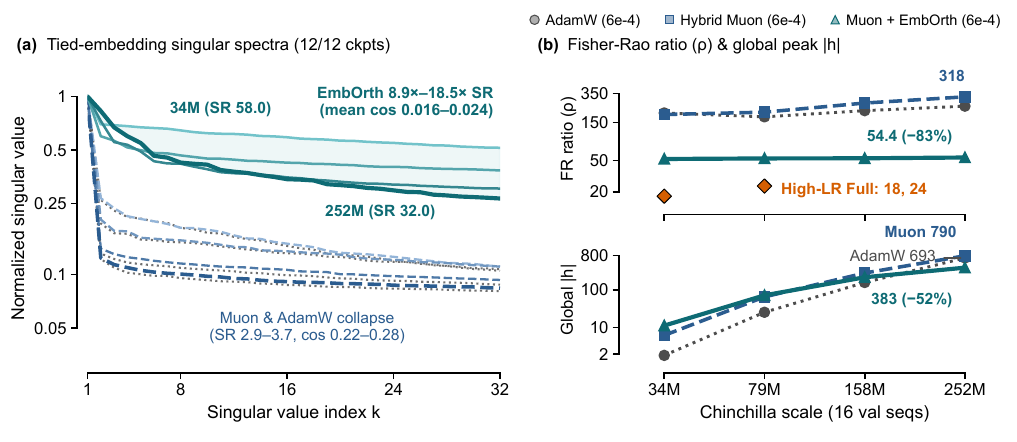}
  \caption{Embedding spectra, Fisher-Rao pullback conditioning, and peak activations across scale. \textbf{(a)} Across all twelve standard-LR checkpoints, AdamW and Hybrid Muon collapse into a low-rank cone, whereas Muon + EmbOrth (Ours) maintains flat spectra across scale. \textbf{(b)} Top: $\rho_{\mathrm{FR}}$ climbs with scale under Hybrid Muon and AdamW, stays flat under EmbOrth (Ours), and drops further under high-LR Full EmbOrth; bottom: EmbOrth halves peak activations at $252\mathrm{M}$, while standard-LR $34\mathrm{M}$ and $79\mathrm{M}$ runs sit above baseline.}
  \label{fig:spectral}
\end{figure*}

\begin{figure*}[!htbp]
  \centering
  \includegraphics[width=\textwidth]{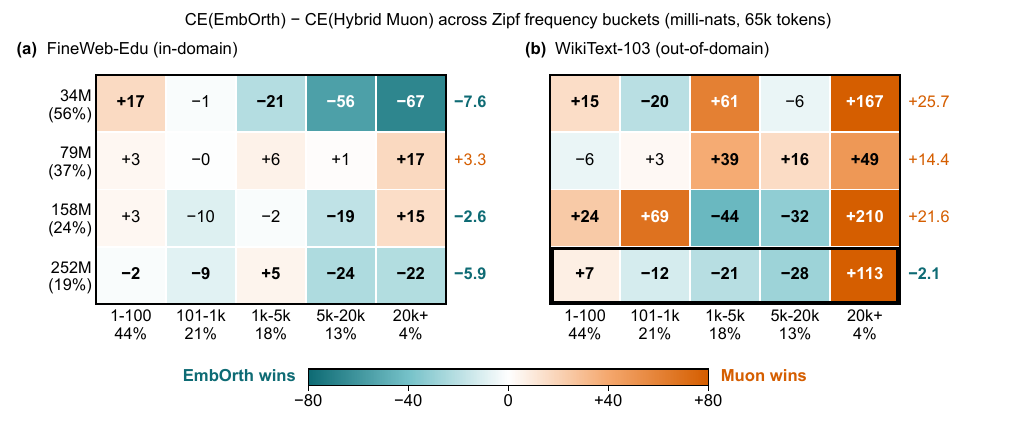}
  \caption{Cross-entropy difference between EmbOrth (Ours) and Hybrid Muon stratified by training token frequency (teal favors EmbOrth, orange favors Hybrid Muon). \textbf{(a)} On FineWeb-Edu, EmbOrth lowers overall cross-entropy at $34\mathrm{M}$, $158\mathrm{M}$, and $252\mathrm{M}$, with its clearest gains in lower-frequency buckets. \textbf{(b)} On WikiText-103, polar mixing incurs a rare-token penalty in the lowest-frequency tail across scales, yet mid-vocabulary gains grow with size until $252\mathrm{M}$ flips net OOD perplexity favorable.}
  \label{fig:zipf}
\end{figure*}

\begin{figure}[!htbp]
  \centering
  \includegraphics[width=234.88pt]{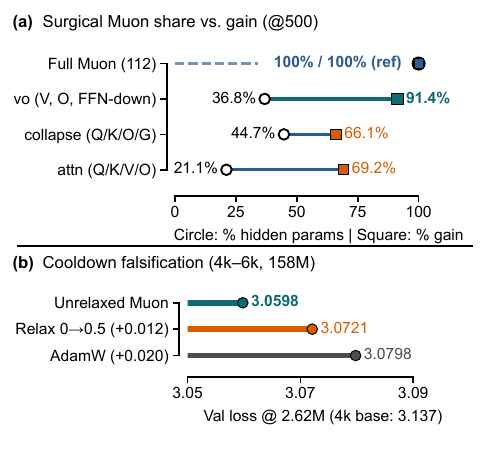}
  \caption{Surgical hidden-layer scope and optimizer cooldown ablations at $158\mathrm{M}$ parameters. \textbf{(a)} Step-500 probes compare the share of hidden weights assigned to Muon (open circles) against the fraction of full-Muon validation gain recovered over AdamW (filled squares), showing residual-write projections recover nearly all gain using $36.8\%$ of hidden parameters. \textbf{(b)} Continuing training from step $4{,}000$ to step $6{,}000$ falsifies late cooldown: keeping Muon unrelaxed achieves the best validation loss.}
  \label{fig:ablations}
\end{figure}

Table~\ref{tab:ablations}, Figure~\ref{fig:spectral}, Figure~\ref{fig:zipf}, and Figure~\ref{fig:ablations} collect cross-scale singular spectra, $158\mathrm{M}$ surgical scope probes, $4\mathrm{k}\to 6\mathrm{k}$ cooldown falsification runs, $34\mathrm{M}$ component/weight-tying/second-seed ablations, and the $65{,}536$-token Zipfian heatmap. Table~\ref{tab:app_zipf} details cross-entropy deltas across all five FineWeb-Edu frequency buckets (Panel~A) and LAMBADA target subtokens (Panel~B). Finally, Table~\ref{tab:app_fisher} reports exact corpus pullback metrics $\bar{G}_{\text{FR}}$, lower-quantile $\lambda_1/\lambda_{p10}$, softmax nullspace energy drop along $v_1(W_{\text{emb}})$, local Fisher-Rao gain per unit $\|h\|_2$, and MSA pairwise SPD distances across all profiled checkpoints.

\begin{table*}[!htbp]
\centering
\caption{Complete mechanistic ablation suite: (A) 158M Step-500 surgical scope, $G_1$ gated attention, and EmbOrth screening; (B) 158M $4\mathrm{k}\to 6\mathrm{k}$ cooldown falsification; (C) 34M component attribution, raw-Muon Zipf failure, RMS-matching removal, untied control, and second-seed verification (all $\eta_{\text{emb}} = 6\times 10^{-4}$).}
\label{tab:ablations}
\small
\resizebox{\textwidth}{!}{%
\begin{tabular}{@{}llccccc@{}}
\toprule
Group & Variant / Configuration & Scope / Regime & \makecell[c]{FW Val\\PPL (or Loss)} & \makecell[c]{WT-103\\PPL} & \makecell[c]{Emb\\SR} & \makecell[c]{Key Mechanism /\\Diagnostic Note} \\
\midrule
\multicolumn{7}{@{}l@{}}{\textbf{A. 158M Surgical Scope and Gate Probes (Step 500, 0.26B tokens, 2.62M val loss)}} \\
158M @ 500 & AdamW Baseline & 0.0\% & 4.1906 (loss) & --- & --- & Baseline ($0.0\%$ gain) \\
158M @ 500 & Attention-only Muon & 21.0\% hid & 3.9863 (loss) & --- & --- & 69.2\% of full gain \\
158M @ 500 & Collapse-set Muon & 44.7\% hid & 3.9954 (loss) & --- & --- & 66.1\% of full gain \\
158M @ 500 & Residual-Write Muon ($W_V,W_O,W_{\text{down}}$) & 36.8\% hid & 3.9207 (loss) & --- & --- & \textbf{91.4\%} of full gain \\
158M @ 500 & Full Hybrid Muon & 100.0\% hid & 3.8952 (loss) & --- & --- & 100.0\% gain; sink $0.104$ \\
158M @ 500 & Gated Attention ($G_1$, iso-params) & 100.0\% hid & 3.9106 (loss) & --- & --- & Sink $-21.2\%$ ($0.104\to 0.082$) \\
158M @ 500 & Muon + EmbOrth & All 2D + Emb & \textbf{3.8851} (loss) & --- & --- & SR $\mathbf{24.9\times}$ ($5.44\to 135.2$) \\
\cmidrule{1-7}
\multicolumn{7}{@{}l@{}}{\textbf{B. 158M Late-Stage Cooldown ($4{,}000 \to 6{,}000$ steps from Hybrid Muon loss $3.1372$)}} \\
158M Cooldown & Hard Muon$\to$AdamW & 0.0\% (4k--6k) & 3.0798 (loss) & --- & --- & $+0.0200$ nats worse \\
158M Cooldown & Spectral Relax ($\alpha: 0\to 0.5$) & Annealed & 3.0721 (loss) & --- & --- & $+0.0123$ nats worse \\
158M Cooldown & Unrelaxed Hybrid Muon & 100.0\% hid & \textbf{3.0598} (loss) & --- & --- & \textbf{Best}; no cooldown \\
\cmidrule{1-7}
\multicolumn{7}{@{}l@{}}{\textbf{C. 34M Attribution, Zipf Row-Norm, Weight-Tying, and Multi-Seed Controls (1,300 steps, 0.68B tokens)}} \\
34M @ 1.3k & AdamW (seed 42) & 0\% & 59.00 & 122.80 & 2.90 & LMB 11952; $|h|\max=1.85$; tail $9.193$ \\
34M @ 1.3k & Hybrid Muon (seed 42) & 43.6\% hid & 47.85 & 91.47 & 3.14 & LMB 3102; $|h|\max=6.25$; tail $8.523$ \\
34M @ 1.3k & Muon + EmbOrth (seed 42) & All 2D + $\alpha=1.0$ & 47.29 & 92.70 & 57.97 & LMB 3425; $|h|\max=11.31$; tail $8.787$ \\
34M @ 1.3k & Hybrid Muon (seed 123) & 43.6\% hid & 48.05 & 93.35 & 3.19 & LMB 3536; $|h|\max=6.78$; tail $8.656$ \\
34M @ 1.3k & Muon + EmbOrth (seed 123) & All 2D + $\alpha=1.0$ & 47.00 & 91.29 & 59.28 & LMB 3154; $|h|\max=9.38$; tail $8.839$ \\
34M @ 1.3k & Raw Muon on Embeddings & 100\% raw Muon & 46.70 & 93.27 & 118.38 & $R_{100}=2.19$ vs $R_{20k+}=0.63$; tail $9.230$ \\
34M @ 1.3k & AdamW Hidden + EmbOrth & Emb only & 56.44 & 120.35 & 57.32 & 98.9\% SR lift; wins 5/6 tasks \\
34M @ 1.3k & Soft EmbOrth ($\alpha=0.5$) & All 2D + $\alpha=0.5$ & 46.85 & 90.03 & 4.43 & LMB 3367; $|h|\max=6.15$; tail $8.648$ \\
34M @ 1.3k & EmbOrth w/o Step C RMS Match & No RMS scale & 61.40 & 129.81 & 63.47 & $|h|\max=15.8$; Step C RMS essential \\
34M @ 1.3k & Untied Embeddings + Muon & Untied 2D hid & 46.85 & 93.59 & 156.90 & MeanCos $0.0005$; untied avoids collapse \\
34M @ 1.3k & Untied Embeddings + EmbOrth & Untied + EmbOrth & 46.87 & 100.03 & 285.63 & MeanCos $0.0002$; untied avoids collapse \\
\bottomrule
\end{tabular}%
}
\end{table*}

\begin{table*}[!htbp]
\centering
\caption{Zipfian token-frequency stratified cross-entropy comparing Hybrid Muon and Muon + EmbOrth ($\Delta = \mathrm{CE}_{\mathrm{EmbOrth}} - \mathrm{CE}_{\mathrm{Muon}}$ in milli-nats; negative = EmbOrth improves). \textbf{Panel A} spans $65{,}536$ tokens per pretraining/OOD corpus; \textbf{Panel B} stratifies all $5{,}153$ LAMBADA target words ($7{,}965$ target subtokens), where $20\mathrm{k}{+}$ tokens form $17.8\%$ of targets (vs.\ $4.0\%$ in training). While $79\mathrm{M}/158\mathrm{M}$ deficits concentrate in $20\mathrm{k}{+}$, $252\mathrm{M}$ spans mid-frequency and tail buckets, leaving $252\mathrm{M}$ LAMBADA regression open.}
\label{tab:app_zipf}
\small
\resizebox{\textwidth}{!}{%
\begin{tabular}{@{}llcccccc@{}}
\toprule
Scale / Pair & Corpus & Overall $\Delta$ & Top 1--100 & 101--1k & 1k--5k & 5k--20k & 20k+ (Tail) \\
\midrule
\multicolumn{8}{@{}l@{}}{\textbf{Panel A. FineWeb-Edu and WikiText-103 ($65{,}536$ tokens/corpus; train share: 43.7\%, 20.5\%, 18.3\%, 13.5\%, 4.0\%)}} \\ \midrule
R1 (34M) & FineWeb-Edu & \textbf{-7.6} & +16.8 & -1.5 & \textbf{-21.5} & \textbf{-55.6} & \textbf{-67.2} \\
R1 (34M) & WikiText-103 & +25.7 & +15.2 & \textbf{-20.1} & +60.8 & \textbf{-5.9} & +166.6 \\
\cmidrule{1-8}
R2 (79M) & FineWeb-Edu & +3.3 & +3.2 & -0.3 & +5.9 & +0.9 & +17.4 \\
R2 (79M) & WikiText-103 & +14.4 & \textbf{-5.7} & +2.9 & +38.6 & +15.7 & +48.6 \\
\cmidrule{1-8}
R3 (158M) & FineWeb-Edu & \textbf{-2.6} & +3.5 & \textbf{-9.9} & -1.5 & \textbf{-18.7} & +15.1 \\
R3 (158M) & WikiText-103 & +21.6 & +23.8 & +68.7 & \textbf{-43.8} & \textbf{-32.4} & +209.8 \\
\cmidrule{1-8}
R4 (252M) & FineWeb-Edu & \textbf{-5.9} & -1.7 & \textbf{-8.5} & +4.9 & \textbf{-23.6} & \textbf{-21.9} \\
R4 (252M) & WikiText-103 & \textbf{-2.1} & +7.2 & \textbf{-11.9} & \textbf{-20.7} & \textbf{-28.4} & +112.7 \\
\midrule
\multicolumn{8}{@{}l@{}}{\textbf{Panel B. LAMBADA Target-Word Subtokens ($5{,}153$ words, $7{,}965$ subtokens; target share: 2.5\%, 19.8\%, 29.4\%, 30.4\%, 17.8\%)}} \\ \midrule
R1 (34M, $6\times 10^{-4}$) & LAMBADA & +63.3 & +58.7 & +130.1 & +128.5 & \textbf{-19.1} & +22.1 \\
R2 (79M, $6\times 10^{-4}$) & LAMBADA & +34.9 & \textbf{-68.9} & +1.8 & +40.9 & +11.9 & +115.8 \\
R2 (79M, $4.8\times 10^{-3}$) & LAMBADA & +21.0 & \textbf{-250.3} & \textbf{-6.4} & +5.5 & +38.0 & +87.2 \\
R3 (158M, $6\times 10^{-4}$) & LAMBADA & \textbf{-78.0} & \textbf{-44.9} & \textbf{-82.3} & \textbf{-146.5} & \textbf{-77.9} & +35.1 \\
R4 (252M, $6\times 10^{-4}$) & LAMBADA & +125.9 & \textbf{-102.9} & +91.2 & +68.9 & +165.5 & +223.9 \\
\bottomrule
\end{tabular}%
}
\end{table*}

\begin{table*}[!htbp]
\centering
\caption{Exact Riemannian Fisher-Rao pullback metric $G_{\mathrm{FR}}(h) = W_{\mathrm{emb}}^\top(\mathrm{diag}(p)-pp^\top)W_{\mathrm{emb}}$ across $34$ profiled checkpoints ($16$ FineWeb-Edu validation sequences, $16{,}384$ tokens) and MSA-style pairwise SPD distances on $\bar{G}_{\mathrm{FR}}$ (Section~\ref{sec:fisher}). Note that $\rho_{\mathrm{FR}} = \lambda_1/\lambda_{\text{med}}$ is the top-to-median Fisher-Rao spectral ratio (rather than $\lambda_1/\lambda_{\min}$, which is ill-conditioned due to softmax logit-shift invariance). Across all $27$ quantile-audited checkpoints ($34\mathrm{M}$--$252\mathrm{M}$), $\bar{G}_{\mathrm{FR}}$ retains full numerical rank $d$ ($10^{-6}$ rel.\ cutoff) while $|\cos(v_1,\mathbf{1}_V)|=0.76$--$0.95$ confirms softmax shift alignment is a near-nullspace; lower-quantile ratios track $\rho_{\mathrm{FR}}$ (at $252\mathrm{M}$, $\lambda_1/\lambda_{p10}: 653.7\to 107.2$ and $\lambda_1/\lambda_{p05}: 737.0\to 120.6$, $-83.6\%$). Final-Layer Peak $|x_L|$ measures max $|x|$ entering the final RMSNorm (layer $L$), distinct from Global Peak $|h|$ across all $L$ post-block layers in Tables~\ref{tab:scaling}--\ref{tab:complementarity}.}
\label{tab:app_fisher}
\small
\resizebox{\textwidth}{!}{%
\begin{tabular}{@{}llcccccccc@{}}
\toprule
Regime & Configuration & \makecell[c]{$\bar{G}_{\mathrm{FR}}$\\SR} & \makecell[c]{Eff.\ Rank\\Ratio} & \makecell[c]{$\rho_{\mathrm{FR}}$\\($\lambda_1/\lambda_{\text{med}}$)} & \makecell[c]{$\lambda_1/\lambda_{p10}$\\Ratio} & \makecell[c]{Softmax\\Null.\ Drop} & \makecell[c]{Local\\FR SR} & \makecell[c]{FR Gain\\$/\|h\|_2$} & \makecell[c]{Final-Layer\\Peak $|x_L|$} \\
\midrule
34M Ladder & AdamW ($6\times 10^{-4}$) & 5.40 & 0.301 & 198.7 & 419.5 & 0.5874 & 4.07 & 0.1074 & 1.85 \\
34M Ladder & Hybrid Muon ($6\times 10^{-4}$) & 5.38 & 0.302 & 190.0 & 412.9 & 0.6254 & 3.81 & 0.1076 & 6.25 \\
34M Ladder & Muon + EmbOrth ($6\times 10^{-4}$) & 16.15 & 0.465 & 52.1 & 100.0 & 0.7256 & 5.06 & 0.1107 & 11.31 \\
\cmidrule{1-10}
34M Abl. & Raw Muon on Embeddings ($6\times 10^{-4}$) & 8.27 & 0.322 & 127.0 & --- & 0.7905 & 4.41 & 0.1310 & 13.61 \\
34M Abl. & AdamW Hidden + EmbOrth ($6\times 10^{-4}$) & 17.25 & 0.492 & 46.5 & --- & 0.7089 & 5.25 & 0.1113 & 3.25 \\
34M Abl. & Soft EmbOrth $\alpha=0.5$ ($6\times 10^{-4}$) & 7.69 & 0.407 & 110.2 & --- & 0.6376 & 4.64 & 0.1061 & 6.15 \\
\cmidrule{1-10}
34M High-LR & Muon + AdamW-emb ($9.6\times 10^{-3}$) & 9.80 & 0.524 & 68.5 & --- & 0.5292 & 4.75 & 0.1447 & 59.70 \\
34M High-LR & Muon + AdamW-emb ($19.2\times 10^{-3}$) & 18.63 & 0.614 & 33.5 & --- & 0.5644 & 5.46 & 0.1580 & 78.81 \\
34M High-LR & Soft EmbOrth $\alpha=0.5$ ($9.6\times 10^{-3}$) & 10.60 & 0.584 & 57.1 & --- & 0.5729 & 5.35 & 0.1503 & 29.34 \\
34M High-LR & Full EmbOrth $\alpha=1.0$ ($9.6\times 10^{-3}$) & 30.41 & 0.732 & 17.7 & --- & 0.4891 & 6.22 & 0.1542 & 23.77 \\
\cmidrule{1-10}
79M Ladder & AdamW ($6\times 10^{-4}$) & 7.12 & 0.357 & 177.6 & 361.5 & 0.5947 & 4.20 & 0.0658 & 18.92 \\
79M Ladder & Hybrid Muon ($6\times 10^{-4}$) & 6.53 & 0.330 & 203.4 & 410.7 & 0.6327 & 4.03 & 0.0640 & 64.96 \\
79M Ladder & Muon + EmbOrth ($6\times 10^{-4}$) & 22.07 & 0.481 & 53.0 & 99.5 & 0.7132 & 5.09 & 0.0714 & 71.23 \\
\cmidrule{1-10}
79M High-LR & Muon + AdamW-emb ($4.8\times 10^{-3}$) & 9.10 & 0.436 & 123.9 & 238.6 & 0.5653 & 4.43 & 0.1139 & 264.80 \\
79M High-LR & Soft EmbOrth $\alpha=0.5$ ($4.8\times 10^{-3}$) & 11.82 & 0.512 & 85.3 & 158.3 & 0.5658 & 4.94 & 0.1146 & 234.96 \\
79M High-LR & Full EmbOrth $\alpha=1.0$ ($4.8\times 10^{-3}$) & 37.39 & 0.667 & 23.7 & 42.8 & 0.5149 & 6.56 & 0.1157 & 72.09 \\
\cmidrule{1-10}
79M Baseline & AF-Muon V2 (def $1.04\times 10^{-3}$) & 7.09 & 0.373 & 171.6 & 345.0 & 0.6686 & 4.04 & 0.3406 & 333.16 \\
79M Baseline & AF-Muon V2 (hi $3.125\times 10^{-3}$) & 11.27 & 0.475 & 98.9 & 204.9 & 0.6119 & 4.77 & 0.9854 & 1128.83 \\
79M Baseline & AdamW Hidden + EmbOrth ($6\times 10^{-4}$) & 24.62 & 0.523 & 44.2 & 82.9 & 0.7027 & 5.66 & 0.0725 & 26.04 \\
\cmidrule{1-10}
79M $\alpha$-Sweep & EmbOrth $\alpha=0.75$ ($4.8\times 10^{-3}$) & 17.24 & 0.582 & 54.9 & 103.5 & 0.5682 & 5.47 & 0.1116 & 160.75 \\
79M $\alpha$-Sweep & EmbOrth $\alpha=0.90$ ($4.8\times 10^{-3}$) & 23.02 & 0.622 & 39.6 & 74.7 & 0.5562 & 6.24 & 0.1115 & 148.82 \\
\cmidrule{1-10}
79M $3$-Seed & Hybrid Muon ($4.8\times 10^{-3}$, seed 123) & 9.12 & 0.438 & 123.7 & 237.8 & 0.5682 & 4.46 & 0.1150 & 237.38 \\
79M $3$-Seed & Full EmbOrth ($4.8\times 10^{-3}$, seed 123) & 38.58 & 0.667 & 23.1 & 41.4 & 0.5378 & 6.14 & 0.1155 & 68.00 \\
79M $3$-Seed & Hybrid Muon ($4.8\times 10^{-3}$, seed 777) & 9.08 & 0.438 & 123.4 & 239.5 & 0.5653 & 4.53 & 0.1151 & 278.51 \\
79M $3$-Seed & Full EmbOrth ($4.8\times 10^{-3}$, seed 777) & 37.35 & 0.667 & 23.7 & 42.4 & 0.5214 & 6.13 & 0.1159 & 69.29 \\
\cmidrule{1-10}
158M Ladder & AdamW ($6\times 10^{-4}$) & 7.56 & 0.356 & 212.6 & 425.0 & 0.5795 & 4.14 & 0.0521 & 155.41 \\
158M Ladder & Hybrid Muon ($6\times 10^{-4}$) & 6.50 & 0.313 & 265.4 & 533.9 & 0.6191 & 3.79 & 0.0529 & 276.50 \\
158M Ladder & Muon + EmbOrth ($6\times 10^{-4}$) & 27.81 & 0.499 & 53.2 & 101.7 & 0.6671 & 5.03 & 0.0571 & 213.93 \\
\cmidrule{1-10}
158M High-LR & Muon + AdamW-emb ($4.8\times 10^{-3}$) & 13.15 & 0.442 & 115.4 & 227.0 & 0.5968 & 4.57 & 0.1125 & 602.99 \\
158M High-LR & Soft EmbOrth $\alpha=0.5$ ($4.8\times 10^{-3}$) & 12.73 & 0.463 & 113.0 & 220.1 & 0.5851 & 4.60 & 0.1162 & 635.70 \\
158M High-LR & Full EmbOrth $\alpha=1.0$ ($4.8\times 10^{-3}$) & 44.58 & 0.637 & 27.4 & 51.6 & 0.6609 & 5.87 & 0.1106 & 263.86 \\
\cmidrule{1-10}
252M Ladder & AdamW ($6\times 10^{-4}$) & 8.19 & 0.357 & 242.4 & 501.7 & 0.5791 & 4.15 & 0.0457 & 415.24 \\
252M Ladder & Hybrid Muon ($6\times 10^{-4}$) & 6.82 & 0.306 & 317.9 & 653.7 & 0.6094 & 3.81 & 0.0482 & 790.02 \\
252M Ladder & Muon + EmbOrth ($6\times 10^{-4}$) & 32.20 & 0.522 & 54.4 & 107.2 & 0.6170 & 5.11 & 0.0527 & 326.61 \\
\midrule
\multicolumn{10}{@{}l@{}}{\textbf{Selected MSA Pairwise Intrinsic SPD Distances on $\bar{G}_{\mathrm{FR}}$ (within matched $d_{\text{model}}$)}} \\
\multicolumn{10}{@{}p{0.96\textwidth}@{}}{
\footnotesize
34M AdamW vs Muon: $d_{\mathrm{AI}}=0.813$ ($\cos_G=0.728$); 34M Muon vs EmbOrth: $d_{\mathrm{AI}}=1.372$ ($\cos_G=0.191$); 34M @9.6e-3 AdamW-emb vs Full: $d_{\mathrm{AI}}=1.068$ ($\cos_G=0.318$); 79M AdamW vs Muon: $d_{\mathrm{AI}}=0.707$ ($\cos_G=0.830$); 79M Muon vs EmbOrth: $d_{\mathrm{AI}}=1.208$ ($\cos_G=0.227$); 79M @4.8e-3 AdamW-emb vs Full: $d_{\mathrm{AI}}=1.082$ ($\cos_G=0.266$); 158M AdamW vs Muon: $d_{\mathrm{AI}}=0.725$ ($\cos_G=0.860$); 158M Muon vs EmbOrth: $d_{\mathrm{AI}}=1.139$ ($\cos_G=0.238$); 158M Muon 6e-4 vs 4.8e-3: $d_{\mathrm{AI}}=2.107$ ($\cos_G=0.571$); 252M AdamW vs Muon: $d_{\mathrm{AI}}=0.784$ ($\cos_G=0.761$); 252M Muon vs EmbOrth: $d_{\mathrm{AI}}=1.103$ ($\cos_G=0.294$).
} \\
\bottomrule
\end{tabular}%
}
\end{table*}

\section{Expanded Out-of-Domain and Zero-Shot Evaluation Suite}
\label{app:extra_eval}

Table~\ref{tab:app_extra_eval} extends our evaluation across $20$ checkpoints from $79\mathrm{M}$ to $252\mathrm{M}$ on three unseen language-modeling corpora ($\mathrm{C4}$-val $523\mathrm{k}$ tokens, $\mathrm{WikiText}$-$2$ test $281\mathrm{k}$ tokens, $\mathrm{PG}$-$19$ test $523\mathrm{k}$ tokens) and five zero-shot multiple-choice benchmarks ($\mathrm{SciQ}$ $1{,}000$, $\mathrm{PIQA}$ $1{,}838$, $\mathrm{OpenBookQA}$ $500$, $\mathrm{ARC}$-Challenge $1{,}172$, $\mathrm{BoolQ}$ $3{,}270$ examples), using identical greedy continuation scoring and length-normalized \texttt{acc\textsubscript{norm}}.

\begin{table*}[!htbp]
\centering
\caption{Expanded out-of-domain perplexity ($\mathrm{C4}$-val, $\mathrm{WikiText}$-$2$ test, $\mathrm{PG}$-$19$ test) and zero-shot multiple-choice accuracy (\texttt{acc\textsubscript{norm}} on $\mathrm{SciQ}$, $\mathrm{PIQA}$, $\mathrm{OpenBookQA}$, $\mathrm{ARC}$-Challenge, $\mathrm{BoolQ}$) across $20$ checkpoints (Appendix~\ref{app:extra_eval}). At $252\mathrm{M}$ ($6\times 10^{-4}$), EmbOrth leads all three OOD corpora ($28.16$, $41.09$, $35.78$) and $\mathrm{PIQA}$ ($66.32\%$) while trailing on $\mathrm{BoolQ}$ ($56.76\%$ vs.\ $61.19\%$). At $79\mathrm{M}$ ($4.8\times 10^{-3}$), intermediate $\alpha \in \{0.75, 0.90\}$ and Full EmbOrth lead $\mathrm{WT}$-$2$ ($62.38$), $\mathrm{SciQ}$ ($66.50\%$), $\mathrm{OBQA}$ ($30.80\%$), $\mathrm{ARC}$-$\mathrm{C}$ ($25.94\%$), and $\mathrm{BoolQ}$ ($61.65\%$) over Hybrid Muon and AF-Muon V2, restoring $\mathrm{BoolQ}$ ($61.4\%$--$61.7\%$) vs.\ standard-LR $\alpha=1.0$ ($48.4\%$--$56.8\%$). Bold = best, underline = second best per group (underline omitted on first-place ties).}
\label{tab:app_extra_eval}
\scriptsize
\renewcommand{\arraystretch}{0.95}
\resizebox{\textwidth}{!}{%
\begin{tabular}{@{}llcccccccc@{}}
\toprule
Group & Configuration & \makecell[c]{C4-val\\PPL} & \makecell[c]{WT-2\\PPL} & \makecell[c]{PG-19\\PPL} & \makecell[c]{SciQ\\acc\textsubscript{norm}} & \makecell[c]{PIQA\\acc\textsubscript{norm}} & \makecell[c]{OBQA\\acc\textsubscript{norm}} & \makecell[c]{ARC-C\\acc\textsubscript{norm}} & \makecell[c]{BoolQ\\acc\textsubscript{norm}} \\
\midrule
 & AdamW & 30.26 & 44.96 & 40.59 & \textbf{69.50}\% & 65.12\% & 31.80\% & \underline{25.60}\% & \underline{60.67}\% \\
 & Hybrid Muon & \underline{28.21} & \underline{41.91} & \underline{36.96} & \underline{69.10}\% & \underline{66.00}\% & \textbf{33.00}\% & \textbf{27.05}\% & \textbf{61.19}\% \\
\multirow{-3}{*}{252M ($6\times 10^{-4}$)} & Muon + EmbOrth & \textbf{28.16} & \textbf{41.09} & \textbf{35.78} & 68.00\% & \textbf{66.32}\% & \underline{32.00}\% & 25.09\% & 56.76\% \\
\cmidrule{1-10}
 & AdamW & 35.72 & 56.03 & 49.42 & \underline{66.90}\% & 61.97\% & 29.20\% & \textbf{25.00}\% & \underline{57.98}\% \\
 & Hybrid Muon & \underline{32.93} & \textbf{50.14} & \underline{45.12} & 66.80\% & \textbf{63.55}\% & \textbf{31.00}\% & \textbf{25.00}\% & \textbf{61.07}\% \\
\multirow{-3}{*}{158M ($6\times 10^{-4}$)} & Muon + EmbOrth & \textbf{32.88} & \underline{50.24} & \textbf{43.81} & \textbf{67.10}\% & \underline{63.28}\% & \underline{30.80}\% & 23.98\% & 55.87\% \\
\cmidrule{1-10}
 & AdamW-emb ($4.8\times 10^{-3}$, $\alpha=0$) & \underline{31.70} & \textbf{46.77} & \textbf{41.57} & \underline{67.60}\% & \textbf{65.29}\% & \underline{32.40}\% & \underline{25.60}\% & \textbf{60.34}\% \\
 & Soft-EmbOrth ($4.8\times 10^{-3}$, $\alpha=0.5$) & \textbf{31.70} & \underline{47.09} & \underline{41.84} & 66.00\% & \textbf{65.29}\% & \textbf{32.60}\% & \textbf{26.45}\% & \underline{53.18}\% \\
\multirow{-3}{*}{158M High-LR} & Full EmbOrth ($4.8\times 10^{-3}$, $\alpha=1.0$) & 31.79 & 47.78 & 43.58 & \textbf{68.80}\% & 63.93\% & 31.60\% & 24.92\% & 49.51\% \\
\cmidrule{1-10}
 & AdamW + AdamW & 48.45 & 78.84 & 66.40 & 60.90\% & 59.85\% & 25.20\% & 22.61\% & \textbf{61.68}\% \\
 & AdamW + EmbOrth ($2\times 2$) & 47.78 & 79.58 & 67.37 & 61.30\% & 59.20\% & \textbf{27.40}\% & 23.12\% & 49.60\% \\
 & Hybrid Muon & \textbf{43.24} & \textbf{67.98} & \textbf{57.03} & \textbf{65.60}\% & \textbf{60.94}\% & \underline{27.00}\% & \underline{23.98}\% & \underline{58.99}\% \\
\multirow{-4}{*}{79M ($6\times 10^{-4}$)} & Muon + EmbOrth & \underline{43.60} & \underline{69.96} & \underline{57.65} & \underline{63.50}\% & \underline{60.66}\% & 26.00\% & \textbf{24.23}\% & 48.38\% \\
\cmidrule{1-10}
 & AF-Muon V2 (def $1.04\times 10^{-3}$) & \textbf{39.86} & 62.87 & 54.99 & \underline{65.90}\% & \textbf{62.13}\% & \underline{30.60}\% & 24.23\% & 60.98\% \\
 & AF-Muon V2 (hi $3.125\times 10^{-3}$) & 41.14 & 64.78 & 57.31 & 64.10\% & 61.21\% & 30.00\% & 24.15\% & 59.72\% \\
 & Hybrid Muon ($4.8\times 10^{-3}$, $\alpha=0$) & 39.92 & 62.88 & \textbf{52.58} & 65.30\% & 61.64\% & 27.80\% & 23.98\% & 60.95\% \\
 & Soft-EmbOrth ($\alpha=0.5$) & \underline{39.88} & 63.80 & 54.63 & 64.60\% & 61.15\% & 27.00\% & \underline{24.92}\% & 61.38\% \\
 & EmbOrth ($\alpha=0.75$) & 40.09 & \textbf{62.38} & 54.56 & 64.00\% & 61.86\% & 26.60\% & \textbf{25.94}\% & \underline{61.53}\% \\
 & EmbOrth ($\alpha=0.90$) & 40.28 & \underline{62.56} & 53.96 & \textbf{66.50}\% & 61.91\% & 28.40\% & 24.66\% & \textbf{61.65}\% \\
\multirow{-7}{*}{79M High-LR / AF} & Full EmbOrth ($\alpha=1.0$) & 40.57 & 63.81 & \underline{53.46} & 64.80\% & \underline{62.02}\% & \textbf{30.80}\% & 23.64\% & 58.78\% \\
\bottomrule
\end{tabular}%
}
\end{table*}

\end{document}